\documentclass[10pt,twocolumn,letterpaper]{article}

\usepackage[pagenumbers]{cvpr} 
\usepackage{multirow}

\usepackage{caption}   
\usepackage{algorithm} 
\usepackage{algpseudocode}

\definecolor{cvprblue}{rgb}{0.21,0.49,0.74}
\usepackage[pagebackref,breaklinks,colorlinks,allcolors=cvprblue]{hyperref}

\def\confName{CVPR}
\def\confYear{2027}

\title{EPGS-World: Contactable Physical Gaussian Worlds for Real-Time Simulation of Robot Interaction with Elastoplastic Environments}

\author{Zhenyu Liang\\
HKUST
\and
Taicong Chen\\
SCUT
\and
Luyu Ju\\
HKUST
\and
Jack C.P. Cheng\\
HKUST
\and
Chi-Keung Tang\\
HKUST
}

\begin{document}

\twocolumn[{%
\renewcommand\twocolumn[1][]{#1}%
\maketitle
\begin{center}
  \centering
  \vspace{-0.2in}
  \includegraphics[width=\textwidth]{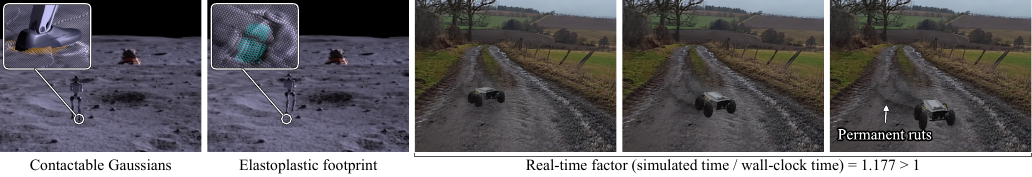}
  \captionof{figure}{\textbf{Step on it, sink in, drive through, all in real time.}
  EPGS-World turns 3D Gaussian splatting scenes into real-to-sim digital twins in which robots interact with photorealistic and mechanically faithful elastoplastic terrain.
  A Unitree G1 presses its foot directly onto the rendered lunar Gaussians, which deform and keep the footprint after the foot lifts off.
  A Scout rover carves permanent ruts into a muddy track while the simulation runs in real time on four RTX 4090 GPUs.}
  \label{fig:teaser}
\end{center}
\vspace{0.5em}
}]

\maketitle

\begin{abstract}
Physically augmented Gaussian splatting can turn real environments into digital twins for training embodied agents. Extending these worlds to deformable terrain is difficult: Gaussian primitives usually serve only as a visual layer, so contact acts on geometry other than the rendered one, and accurate elastoplastic solvers such as the material point method (MPM) are too costly for real-time interaction. We present \textbf{EPGS-World}, a framework for real-time simulation of robot interaction with elastoplastic Gaussian environments. Contactable deformable Gaussian primitives share one evolving covariance for rendering and contact, and an elastic fabric (EF) law prevents elongated or flattened Gaussians under plastic flow. Windowed multiresolution simulation concentrates fine resolution around anticipated robot contact and integrates only an active window following the robot. A cooperative multi-GPU solver groups coupled contacts into clusters and exchanges data through host memory without peer-to-peer links. Experiments on five reconstructed scenes show that EPGS-World keeps contact on the rendered Gaussians more faithfully than prior physical Gaussian methods and, unlike prior elastoplastic solvers, runs in real time on consumer GPUs. EPGS-World provides embodied agents with simulation worlds for training, testing, and benchmarking interactive behaviors on deformable terrains, combining visual realism, continuum physical fidelity, and real-time throughput on consumer hardware.
\end{abstract}

\section{Introduction}
\label{sec:intro}

Embodied agents are increasingly trained and evaluated in digital twins of real environments, since collecting robot interaction data is slow, costly, and often unsafe. 3D Gaussian Splatting (3DGS)~\cite{kerbl20233d} reconstructs photorealistic scenes from images and renders them in real time, becoming the visual foundation of robot simulation for manipulation, navigation, and locomotion~\cite{qureshi2025splatsim,xie2025vid2sim,escontrela2025gaussgym,chen2026quadverse,abouchakra2024embodied}. Its renderings closely match real images, so policies trained in these worlds transfer to real robots with a reduced visual sim-to-real gap~\cite{qureshi2025splatsim,escontrela2025gaussgym,abouchakra2025realissim,zhang2026real2sim}. Their physics, however, usually treats the ground as rigid, whereas real robots often traverse sand, snow, mud, and farmland, where sinkage, slip, and permanent ruts govern traction and stability~\cite{wong2008theory,choi2023deformable,keller2019agricultural}. This calls for physical Gaussian worlds that stay photorealistic, deform under contact, and run at interactive rates.

Building such worlds raises two problems. First, many interactive systems render with Gaussians but simulate with separate meshes, particles, or spring networks~\cite{jiang2024vrgs,borycki2026gasp,liu2026scenelevel,jiang2025phystwin,abouchakra2024embodied,zhang2026real2sim}, and methods that drive Gaussians with continuum mechanics typically resolve contact at particle centers~\cite{xie2024physgaussian,feng2025gaussiansplashing}. Contact thus acts on geometry other than the ellipsoids seen by the camera, and large plastic deformation stretches the Gaussians into unstable needle-like shapes that degrade both rendering and contact. Second, accurate elastoplastic response calls for solvers such as the material point method (MPM)~\cite{sulsky1994particle,stomakhin2013snow,klar2016drucker}, whose cost grows rapidly with scene extent and resolution. Existing real-time and multi-GPU MPM relies on NVLink or peer-to-peer links between data-center GPUs~\cite{fei2021principles,wang2020multigpu}, whereas consumer GPUs must route shared data through the CPU, eroding the benefit of additional devices.

In this paper, we present EPGS-World (\textbf{\underline{E}}lasto\textbf{\underline{P}}lastic \textbf{\underline{G}}aussian \textbf{\underline{S}}platting \textbf{\underline{World}}), a framework for real-time simulation of contactable interaction between robots and elastoplastic environments. Our premise is that one primitive should serve both rendering and contact: the evolving covariance of our contactable deformable Gaussian primitives defines both the rendered ellipsoid and the contact support. An elastic fabric (EF) law derives the Gaussian shape from elastic deformation and bounded plastic volume change, keeping primitives well conditioned while the material retains its irreversible deformation. For efficiency, we exploit the spatial locality of robot interaction and its predictability from the planned motion: we keep fine resolution only where contact is anticipated, merge particles elsewhere, and integrate only an active window following the robot. Finally, clusters of coupled contacts are solved on separate GPUs that exchange grid contributions through host memory, without peer-to-peer access. Our contributions are as follows:
\begin{itemize}
    \item \textbf{Contactable deformable Gaussian primitives with the EF law.} Rendering and contact share one evolving covariance, which realizes \textit{what you see is what you touch}, while the EF law prevents Gaussians from becoming elongated or flattened under compression and plastic flow.
    \item \textbf{Windowed multiresolution simulation.} Computation is concentrated around anticipated robot contact, particles outside this region are merged into coarser parents, and a moving active window retains the state and permanent imprints of the material it leaves behind.
    \item \textbf{A cooperative multi-GPU solver for consumer GPUs.} Contact-Anticipating Bottleneck Partition (CABP) groups coupled contacts and balances the workload across devices, and GPU-initiated exchange through mapped host memory keeps the CPU outside the substep loop, enabling multi-GPU cooperation without P2P links.
\end{itemize}


\section{Related Work}
\label{sec:review}

\subsection{Physics-Based Gaussian Splatting}
PhysGaussian established a foundation for physical Gaussian simulation by coupling Gaussian evolution with continuum mechanics~\cite{xie2024physgaussian}. Subsequent methods explore particle dynamics~\cite{feng2025gaussiansplashing} and spring networks~\cite{zhong2024springgaus,jiang2025phystwin}, while others use video priors to estimate physical parameters~\cite{zhang2024physdreamer,liu2024physics3d}. Many interactive systems use Gaussians for rendering and separate meshes or particles for physical simulation, supporting VR editing, heterogeneous scenes, and robot interaction~\cite{jiang2024vrgs,borycki2026gasp,luo2025vrdoh,liu2026scenelevel,zhang2026real2sim,qureshi2025splatsim,chen2026quadverse}. Their contact geometry therefore differs from the covariance ellipsoids used for rendering. Gaussian ellipsoids also support collision checking for navigation~\cite{chen2025splatnav,chen2025safersplat}, without modeling deformable contact dynamics. We instead use each deformable Gaussian's rendering covariance to define its contact support. Normal and frictional impulses act on the same evolving ellipsoids used for rendering, realizing \emph{what you see is what you touch}.

\subsection{Robot-Environment Interaction Simulation}
Widely used robot simulators emphasize rigid body contact~\cite{todorov2012mujoco,makoviychuk2021isaacgym,freeman2021brax,xiang2020sapien}, which alone cannot capture permanent imprints or material redistribution. MPM and related numerical solvers resolve material deformation and contact forces~\cite{stomakhin2013snow,klar2016drucker,hu2019chainqueen,du2022diffpd,li2020ipc}. For robot interaction at the object scale, these solvers support elastoplastic manipulation~\cite{huang2021plasticinelab,li2023dexdeform}, coupled dynamics of rigid and deformable bodies~\cite{liu2024softmac,zong2024convex}, and material identification from interaction observations~\cite{yang2025dpsi,chen2026empm}. Scaling these simulations to larger environments at fine resolution substantially increases computational cost. Adaptive resolution and GPU optimization reduce this cost~\cite{hu2020difftaichi,gao2017agimp,gao2018gpu,wang2020multigpu,lin2025ubsoft}. For example, Fei et al.\ report real-time snow and fountain simulations using four Tesla V100 GPUs connected by NVLink~\cite{fei2021principles}. However, maintaining deformation and contact force fidelity across large reconstructed environments remains challenging at real-time rates on consumer GPUs. Our multiresolution particle layout, moving active window, and cooperative multi-GPU solver enable real-time robot interaction with elastoplastic Gaussian environments on consumer GPUs.

\section{Preliminaries on 3D Gaussian Splatting}
\label{sec:preliminaries}

3D Gaussian Splatting (3DGS) represents a scene using anisotropic Gaussian ellipsoids~\cite{kerbl20233d}. Each Gaussian has a center $\mathbf{x}_p$, covariance $\Sigma_p$ encoding its shape, opacity $o_p$, and view-dependent color $\mathbf{c}_p$, with its spatial kernel defined as
\begin{equation}
G_p(\mathbf{y})
=
\exp\!\left[
-\frac12
(\mathbf{y}-\mathbf{x}_p)^{\mathsf T}
\Sigma_p^{-1}
(\mathbf{y}-\mathbf{x}_p)
\right].
\label{eq:prelim_gaussian}
\end{equation}
After projection onto the image plane, Gaussian colors are combined at pixel $\boldsymbol{\xi}$ by alpha compositing:
\begin{equation}
\mathbf{I}(\boldsymbol{\xi})
=
\sum_{p\in\mathcal{N}(\boldsymbol{\xi})}
\mathbf{c}_p\alpha_p(\boldsymbol{\xi})
\prod_{q<p}\left[1-\alpha_q(\boldsymbol{\xi})\right],
\label{eq:prelim_rendering}
\end{equation}
where $\alpha_p(\boldsymbol{\xi})$ is the pixel opacity obtained by multiplying $o_p$ by the projected Gaussian value at $\boldsymbol{\xi}$. The set $\mathcal{N}(\boldsymbol{\xi})$ contains the contributing Gaussians ordered from front to back, with $q<p$ denoting Gaussians preceding $p$. Further details can be found in~\cite{kerbl20233d}.

\begin{figure*}[t]
  \centering
  \includegraphics[width=\textwidth]{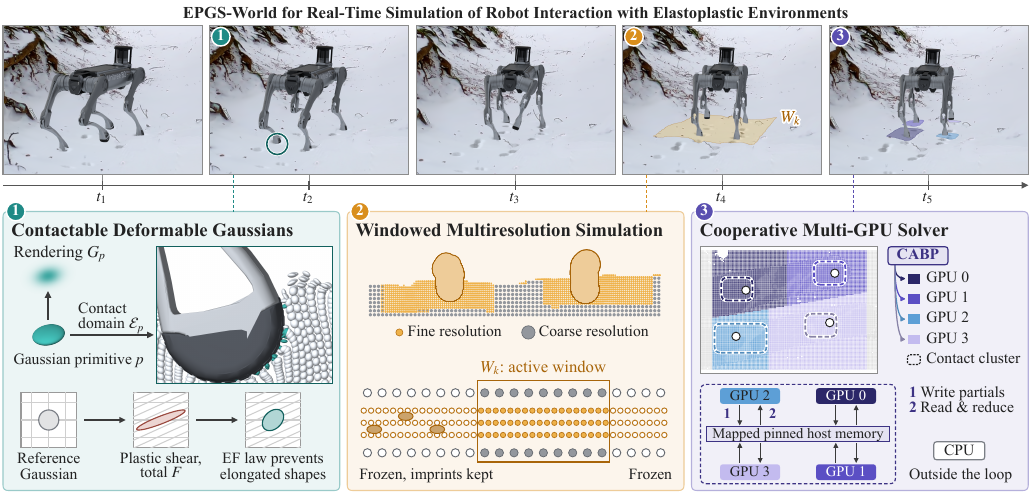}
  \caption{\textbf{Overview of EPGS-World} on the snow scene with a Unitree B2.
  (1)~\textbf{Contactable deformable Gaussians.} Rendering and contact share one covariance (\textit{what you see is what you touch}), and the EF law prevents elongated or flattened Gaussians.
  (2)~\textbf{Windowed multiresolution simulation.} Fine particles are kept only near anticipated contacts, and only a moving active window is integrated, while the material behind it keeps its imprints.
  (3)~\textbf{Cooperative multi-GPU solver.} CABP distributes contact clusters across GPUs with balanced load, and GPU-initiated exchange through mapped host memory keeps the CPU outside the substep loop. Please zoom in for more details.
}
  \label{fig:framework}
\end{figure*}

\section{Methodology}
\label{sec:method}

We propose EPGS-World for contactable interaction between robots and elastoplastic environments with real-time physical simulation. Fig.~\ref{fig:framework} gives an overview.

\subsection{Contactable Gaussian Primitives}
\label{sec:method_contact_gs}

To use 3DGS ellipsoids for both rendering and contact, we define a shared covariance. Each contactable Gaussian particle has a center $\mathbf{x}_p$, mass $m_p$, reference radius $r_{0,p}$, and a shape map $A_p$ that preserves orientation. Its rendering covariance $\Sigma_p$ and contact domain $\mathcal{E}_p$ are defined as
\begin{equation}
\begin{aligned}
\Sigma_p &= r_{0,p}^{\,2} A_p A_p^{\mathsf T}, \\
\mathcal{E}_p &= \left\{\mathbf{y}:
(\mathbf{y}-\mathbf{x}_p)^{\mathsf T}
\Sigma_p^{-1}
(\mathbf{y}-\mathbf{x}_p) \leq 1
\right\}.
\end{aligned}
\label{eq:shared_gaussian_geometry}
\end{equation}
The renderer and contact solver therefore share the same center, orientation, and principal scales. Since a Gaussian has infinite support, we use the finite ellipsoid $\mathcal{E}_p$ as its physical contact domain. This domain is defined in three dimensions and is independent of image opacity boundaries and screen space filtering.

For a given unit contact normal $\mathbf{n}$, the support point of the Gaussian ellipsoid along $-\mathbf{n}$ is
\begin{equation}
\mathbf{y}_p(\mathbf{n})
=
\mathbf{x}_p-
\frac{\Sigma_p\mathbf{n}}
{\sqrt{\mathbf{n}^{\mathsf T}\Sigma_p\mathbf{n}}}.
\label{eq:gaussian_support_point}
\end{equation}
We use this analytic support map in contact queries against convex robot primitives and their unions. Contact is resolved at the resulting contact point $\mathbf{y}_p$ on the same Gaussian ellipsoid used for rendering.

To incorporate this contact into the MPM update, we first reconstruct the velocity at the Gaussian ellipsoid contact point $\mathbf{y}_p$ from the grid node velocities $\mathbf{u}_i$:
\begin{equation}
\mathbf{u}(\mathbf{y}_p)
=
\sum_i \alpha_{ip}\mathbf{u}_i.
\label{eq:contact_velocity_reconstruction}
\end{equation}
The contact point $\mathbf{y}_p$ is offset from the Gaussian center $\mathbf{x}_p$, so their velocities can differ under rotation and deformation. We account for this offset using the local affine velocity reconstruction of APIC ~\cite{jiang2017angular,jiang2015affine}:
\begin{equation}
\begin{aligned}
\alpha_{ip}
&=
w_{ip}\left[
1+\mathbf{d}_{ip}^{\mathsf T}D_p^{-1}
(\mathbf{y}_p-\mathbf{x}_p)
\right],\\
\mathbf{d}_{ip}
&=\mathbf{x}_i-\mathbf{x}_p,\qquad
D_p=\sum_i w_{ip}\mathbf{d}_{ip}\mathbf{d}_{ip}^{\mathsf T}.
\end{aligned}
\label{eq:affine_contact_weights}
\end{equation}
Here, $p$ indexes Gaussian particles and $i$ indexes grid nodes. The weight $w_{ip}$ is the grid interpolation weight evaluated at the Gaussian center $\mathbf{x}_p$, and $\mathbf{x}_i$ is the position of node $i$. The vector $\mathbf{d}_{ip}$ is the offset from the Gaussian center to node $i$, and $D_p$ is the local second moment matrix.

Using the contact gap and the relative velocity between the robot and the material at the contact point, the solver determines the contact impulse $\mathbf{j}$ subject to unilateral contact and Coulomb friction constraints~\cite{stewart1996implicit}. We transfer this impulse to the MPM grid using the same weights:
\begin{equation}
\Delta\mathbf{p}_i=\alpha_{ip}\mathbf{j},
\label{eq:contact_impulse_transfer}
\end{equation}
where $\mathbf{j}$ acts on the material and $\Delta\mathbf{p}_i$ is the momentum increment at node $i$. MPM then uses the updated grid state to advance Gaussian particle motion and deformation.

\begin{figure}[t]
    \centering
    \includegraphics[width=\columnwidth]{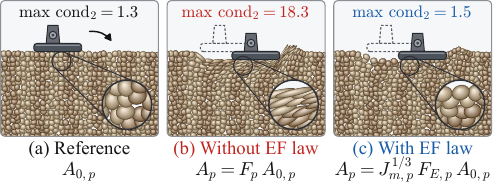}
    \caption{
    \textbf{Controlling Gaussian elongation with the EF law.}
    Plastic shear elongates Gaussians without EF law (max.\ aspect ratio $18.3$).
    EF law keeps this ratio near the reference ($1.5$ vs.\ $1.3$) while retaining the imposed plastic deformation and indentation.
    }
    \label{fig:ef_gaussian_shape}
\end{figure}

\subsection{EF Law for Gaussian Shape Control}
\label{sec:elastic_fabric}

Updating the Gaussian shape map $A_p$ directly from the total MPM deformation can produce excessively elongated ellipsoids under accumulated plastic shear (Fig.~\ref{fig:ef_gaussian_shape}(b)), which degrades both rendering and contact since they share the covariance $\Sigma_p$. Our elastic fabric (EF) law instead determines the Gaussian shape from elastic deformation and adjusts its scale by plastic volume change.

For particle $p$, let $J_p$ be the total volume ratio relative to its reference volume and $F_{E,p}$ the elastic deformation gradient after constitutive return mapping~\cite{klar2016drucker}. The plastic volume ratio is $J_{P,p}=J_p/\det F_{E,p}$. We cap it as $J_{m,p}=\min(J_{P,p},J_{\max,p})$ with the dilation limit $J_{\max,p}=\rho_{0,p}/\rho_{\min,p}$, where $\rho_{0,p}$ is the reference density and $\rho_{\min,p}$ a prescribed minimum density, and store any expansion beyond the cap in the void volume factor $J_{v,p}=J_{P,p}/J_{m,p}$. The Gaussian shape map is then rebuilt as
\begin{equation}
A_p=J_{m,p}^{1/3}F_{E,p}A_{0,p},
\label{eq:ef_shape_update}
\end{equation}
where $A_{0,p}$ is a fixed reference shape map encoding the initial shape and orientation. Since $J_{m,p}^{1/3}$ is a uniform scale that leaves the aspect ratio unchanged, $\operatorname{cond}_2(A_p)\leq\operatorname{cond}_2(F_{E,p})\operatorname{cond}_2(A_{0,p})$, where $\operatorname{cond}_2$ denotes the ratio of the largest to smallest singular value. With bounded elastic distortion and reference anisotropy, accumulated plastic shear therefore cannot elongate the Gaussians without bound (Fig.~\ref{fig:ef_gaussian_shape}(c)). The updated $A_p$ defines the shared rendering and contact covariance through Eq.~\eqref{eq:shared_gaussian_geometry}, while particle positions and constitutive history retain the irreversible deformation and permanent imprints.

\subsection{Windowed Multiresolution Simulation}
\label{sec:windowed_multiresolution}

Integrating the entire scene at the finest particle resolution is costly. We reduce this cost through two strategies: a multiresolution Gaussian particle layout prepared before simulation and a moving active window that limits time integration during simulation.

\begin{figure}[t]
    \centering
    \includegraphics[width=\columnwidth]{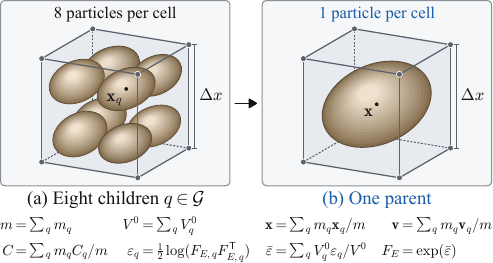}
    \caption{Particle merging outside the protected contact region for multiresolution simulation.}
    \label{fig:particle_merge}
\end{figure}

\paragraph{Multiresolution Gaussian particles.}
Let $\mathcal{B}_\ell(s)$ be the planned geometry of robot contact body $\ell$ at time $s$. We define the protected contact region as
\begin{equation}
\mathcal{C}(t)=
\left(
\bigcup_\ell
\bigcup_{s\in[t,t+T]}
\mathcal{B}_\ell(s)
\right)
\oplus\mathbb{B}(R).
\label{eq:protected_contact_region}
\end{equation}
The Minkowski sum with a ball $\mathbb{B}(R)$ of radius $R$ adds a margin for material support and motion uncertainty.

We retain fine Gaussian particles in the protected contact region. Outside of it, we merge each eligible group $\mathcal{G}$ of eight neighboring children into one parent before simulation (Fig.~\ref{fig:particle_merge}). Children in a group share the same material and have compatible elastic states. We sum child masses $m_q$ and reference volumes $V_q^0$ to obtain $m$ and $V^0$. Positions $\mathbf{x}_q$, velocities $\mathbf{v}_q$, and APIC affine matrices $C_q$ are averaged by mass to obtain $\mathbf{x}$, $\mathbf{v}$, and $C$. We average child Hencky strains $\varepsilon_q$, computed from elastic gradients $F_{E,q}$, by reference volume to obtain $\bar{\varepsilon}$, then reconstruct the parent elastic gradient $F_E$. Constitutive histories use the same volume weights. These rules preserve total mass, reference volume, centroid, and linear momentum without changing grid spacing or interpolation. For common elastic parameters, they also preserve the sum of Kirchhoff stresses weighted by reference volume~\cite{klar2016drucker}.

This stress consistency, together with partition of unity and linear reproduction, preserves the net internal force and its first spatial moment at the merging state:
\begin{equation}
\sum_i\Delta\mathbf{f}_i=\mathbf{0},
\qquad
\sum_i\Delta\mathbf{f}_i\mathbf{x}_i^{\mathsf T}=\mathbf{0},
\label{eq:merge_force_moments}
\end{equation}
where $\Delta\mathbf{f}_i=-\sum_qV_q^0\tau_q\nabla w_i(\mathbf{x}_q)+V^0\bar{\tau}\nabla w_i(\mathbf{x})$ is the internal force at node $i$ before merging minus that after merging. Here, $\tau_q$ and $\bar{\tau}$ are the child and parent Kirchhoff stresses, $w_i$ is the nodal interpolation function, $\nabla w_i$ its spatial gradient, and $\mathbf{x}_i$ the node position.

\paragraph{Moving active window.}
Particle resolution remains fixed while the integration domain follows the robot. At scheduled batch boundaries $t_k$, we translate a rectangular window $\mathcal{W}_k$ using measured robot motion, with a forward allowance until the next update. Its origin is $\mathbf{o}_k=\mathbf{o}_0+\Delta x\,\mathbf{k}_k$, where $\mathbf{o}_0$ is the initial origin, $\Delta x$ is the grid spacing, and $\mathbf{k}_k\in\mathbb{Z}^3$ is an integer lattice offset. The window covers the measured contact geometry with a mechanical buffer:
\begin{equation}
\left(\bigcup_\ell
\mathcal{B}^{\mathrm{meas}}_\ell(t_k)\right)
\oplus\mathbb{B}(b)
\subseteq\mathcal{W}_k,
\label{eq:moving_window}
\end{equation}
where $\mathcal{B}^{\mathrm{meas}}_\ell$ is the current geometry of contact body $\ell$ and $b$ is the buffer width.

For substeps $t_n\in[t_k,t_{k+1})$, let $\mathcal{A}_k$ contain the fine and parent particles assigned to the active window cells. The local grid includes all nodes $\mathcal{I}_k^n=\bigcup_{p\in\mathcal{A}_k}\{i:w_i(\mathbf{x}_p^n)\neq0\}$ required by their interpolation stencils. Only active particles contribute to grid assembly and undergo state updates:
\begin{equation}
\mathbf{z}_p^{n+1}
=
\begin{cases}
\Phi_p^{\mathrm{MPM}}
\!\left(\{\mathbf{z}_q^n\}_{q\in\mathcal{A}_k}\right),
& p\in\mathcal{A}_k,\\
\mathbf{z}_p^n,
& p\notin\mathcal{A}_k.
\end{cases}
\label{eq:window_state_update}
\end{equation}
Here, $\mathbf{z}_p$ contains position, velocity, APIC affine motion, elastic and plastic states, and Gaussian support; $\Phi_p^{\mathrm{MPM}}$ denotes its update in one coupled MPM substep.

On each shift, overlapping particles continue from current states, outgoing particles freeze at their last committed states, and incoming particles resume from stored states. Transient grid quantities are rebuilt from the active set, without particle resampling or loss of stored plastic deformation, including permanent contact imprints.

\begin{figure}[t]
    \centering
    \includegraphics[width=\columnwidth]{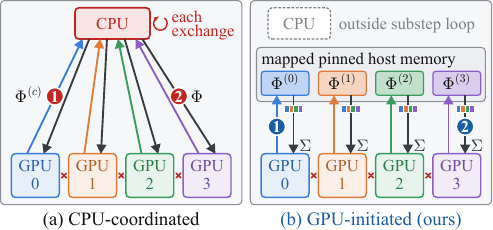}
    \caption{
    \textbf{GPU-initiated exchange through mapped host memory.}
    (a) The CPU reduces GPU partials at each exchange.
    (b) GPUs write their local partials (1), then read and reduce all partials (2), keeping the CPU outside the substep loop.
    }
    \label{fig:gpu_exchange}
\end{figure}

\subsection{Cooperative Multi-GPU Solver}
\label{sec:cooperative_multi_gpu}

Within the active window, we distribute MPM and contact computations across $K$ GPUs. On consumer GPUs without P2P or NVLink, efficient execution requires reducing communication overhead while preserving contact coupling~\cite{wang2020multigpu}.

\paragraph{GPU-initiated exchange through mapped host memory.}
An implementation with CPU coordination stops GPU kernels, transfers shared grid contributions to the host for reduction, and copies the sums back before relaunching, as illustrated in Fig.~\ref{fig:gpu_exchange}(a). Each exchange incurs host synchronization and kernel launch overhead~\cite{gupta2012study}.

We instead let GPU kernels exchange data directly through mapped pinned host memory over PCIe (Fig.~\ref{fig:gpu_exchange}(b)). Each GPU runs a batch of substeps in a persistent cooperative CUDA kernel~\cite{gupta2012study}. Bulk particle states remain in device memory; only shared grid partials, robot coupling data, and synchronization flags are exchanged. Each GPU publishes an aligned epoch flag after its payload writes are synchronized and visible to peers~\cite{hower2014heterogeneous}. One polling block per GPU waits for required peer epochs before releasing local work to read payloads and reduce contributions in a fixed GPU order. Buffers alternate by substep parity and are reused only after readers finish. Single writer mailboxes avoid costly atomic accumulation by multiple GPUs in host memory.

\paragraph{Contact partitioning and global coupling.}
We introduce Contact-Anticipating Bottleneck Partition (CABP) to divide the MPM and contact computations among GPUs. CABP links two robot contact bodies whenever their anticipated contact stencils may reach the same material particles or grid nodes, so that their contact responses can interact through the material. Each connected component of these links forms a contact cluster, and the constraints of a cluster are solved jointly on a single GPU. Clusters and their surrounding material are then assigned to GPUs so that MPM and contact costs are balanced and the number of shared grid nodes stays small. Every active particle and every contact row has exactly one owning GPU.

Within each substep, shared grid contributions are assembled as
\begin{equation}
\Phi_i^{(c)}=\sum_{p\in\mathcal{O}_c}\phi_{ip},
\qquad
\Phi_i=\sum_{c=0}^{K-1}\Phi_i^{(c)}.
\label{eq:multi_gpu_grid_assembly}
\end{equation}
Here, $\mathcal{O}_c$ is the particle set owned by GPU $c$, and $\phi_{ip}$ is particle $p$'s contribution to node $i$, such as mass, momentum, or internal force. The quantities $\Phi_i^{(c)}$ and $\Phi_i$ are local and global nodal sums. With complete interpolation stencils, this matches single GPU assembly in exact arithmetic.

For a given robot motion, clusters with disjoint material contact stencils can solve independently. Coupling through the articulated robot is retained by a six dimensional impulse wrench per rigid link~\cite{featherstone2008rigid}:
\begin{equation}
\mathbf{w}_\ell=
\begin{bmatrix}
\sum_{a\in\ell}\mathbf{j}_a\\
\sum_{a\in\ell}
(\mathbf{y}_a-\mathbf{o}_\ell)\times\mathbf{j}_a
\end{bmatrix}.
\label{eq:link_impulse_wrench}
\end{equation}
Here, $a$ indexes contacts on link $\ell$, $\mathbf{j}_a$ is the impulse applied to the material at $\mathbf{y}_a$, and $\mathbf{o}_\ell$ is the link reference point. The linear and angular impulse blocks exactly represent rigid link loading with six scalars per contacting link.

The robot generalized velocity increment is
\begin{equation}
\Delta\mathbf{v}_r
=
-A_r\sum_\ell\mathcal{J}_\ell^{\mathsf T}\mathbf{w}_\ell,
\qquad
A_r=(M_r+hD_r)^{-1},
\label{eq:robot_impulse_update}
\end{equation}
where $\mathcal{J}_\ell$ is the link spatial Jacobian, $M_r$ and $D_r$ are robot inertia and damping matrices, and $h$ is the substep duration. The admittance $A_r$ maps generalized impulse to velocity change. The negative sign applies the opposite reaction, and the robot state is synchronized across GPUs.


\section{Experiments}
\label{sec:experiment}

We evaluate EPGS-World on five reconstructed 3DGS scenes that pair different robots with different elastoplastic terrains: a Unitree G1 humanoid on lunar regolith, a Scout wheeled rover on soft mud, a Unitree B2 quadruped on snow, a Unitree Go2 quadruped on a sand dune, and a Husky wheeled robot on farmland soil. The scenes cover legged and wheeled locomotion as well as granular, cohesive, and compressible materials, so that contact patterns, sinkage, and permanent imprints vary substantially across cases. Each scene is reconstructed from real captured images, and its ground is simulated with our elastoplastic constitutive model on a $10\,$mm grid. All experiments run on a single workstation with four consumer RTX 4090 GPUs, which provide no NVLink or peer-to-peer connection.

\begin{table}[t]
  \caption{\textbf{Accuracy under acceleration.} Relative errors (\%) with respect to $\mathcal{R}$ in closed loop (CL) and replay (RP): trajectory error $e_x$ relative to the travelled distance, contact force history $e_F$, mean peak contact force $e_{F,\mathrm{pk}}$, final rut depth $e_h$, and final pressed volume $e_V$. The tolerances follow the repeatability of standardized off-road vehicle tests~\cite{creager2017drawbar}.}
  \label{tab:accuracy}
  \centering
  \footnotesize
  \setlength{\tabcolsep}{3.6pt}
  \begin{tabular}{@{}llccccc@{}}
    \toprule
    Scene & Mode & $e_x$ & $e_F$ & $e_{F,\mathrm{pk}}$ & $e_h$ & $e_V$ \\
    \midrule
    \multirow{2}{*}{Moon (G1)}     & CL & 1.27 & 6.51 & 7.38 & 2.00 & 2.89 \\
                                   & RP & --   & 4.13 & 7.70 & 0.14 & 0.36 \\
    \multirow{2}{*}{Mud (Scout)}   & CL & 0.33 & 1.14 & 3.82 & 2.23 & 7.01 \\
                                   & RP & --   & 1.90 & 2.04 & 1.63 & 4.35 \\
    \multirow{2}{*}{Snow (B2)}     & CL & 0.03 & 0.71 & 0.81 & 1.26 & 2.03 \\
                                   & RP & --   & 1.42 & 1.76 & 1.23 & 0.67 \\
    \multirow{2}{*}{Dune (Go2)}    & CL & 0.04 & 2.44 & 0.75 & 3.97 & 1.75 \\
                                   & RP & --   & 4.68 & 2.39 & 4.20 & 1.25 \\
    \multirow{2}{*}{Farm (Husky)}  & CL & 0.04 & 0.45 & 2.64 & 1.37 & 3.06 \\
                                   & RP & --   & 1.47 & 0.72 & 1.17 & 2.25 \\
    \midrule
    Tolerance & & 2 & 8 & 8 & 8 & 8 \\
    \bottomrule
  \end{tabular}
\end{table}

\subsection{Accuracy under Acceleration}
\label{sec:exp_accuracy}

We first verify that the accelerations in Sec.~\ref{sec:windowed_multiresolution} and~\ref{sec:cooperative_multi_gpu} preserve the simulated interaction. For each scene, a reference solution $\mathcal{R}$ uses the same constitutive model and contact formulation, but keeps every particle at the finest resolution, integrates the whole terrain at every substep, and runs on a single GPU. We compare EPGS-World with $\mathcal{R}$ in closed loop, where the controller responds to the simulated contact, and in replay, where both follow the same prescribed motion. Following the repeatability of standardized off-road vehicle tests~\cite{creager2017drawbar}, we require trajectory errors below $2\%$ of the travelled distance and force and deformation errors below $8\%$. As shown in Table~\ref{tab:accuracy}, all scenes meet these tolerances in both modes, and 41 of the 45 errors are even below $5\%$. The accelerations thus preserve trajectories, contact forces, and permanent deformation within the variability of physical experiments.

\begin{figure*}[t]
  \centering
  \includegraphics[width=\textwidth]{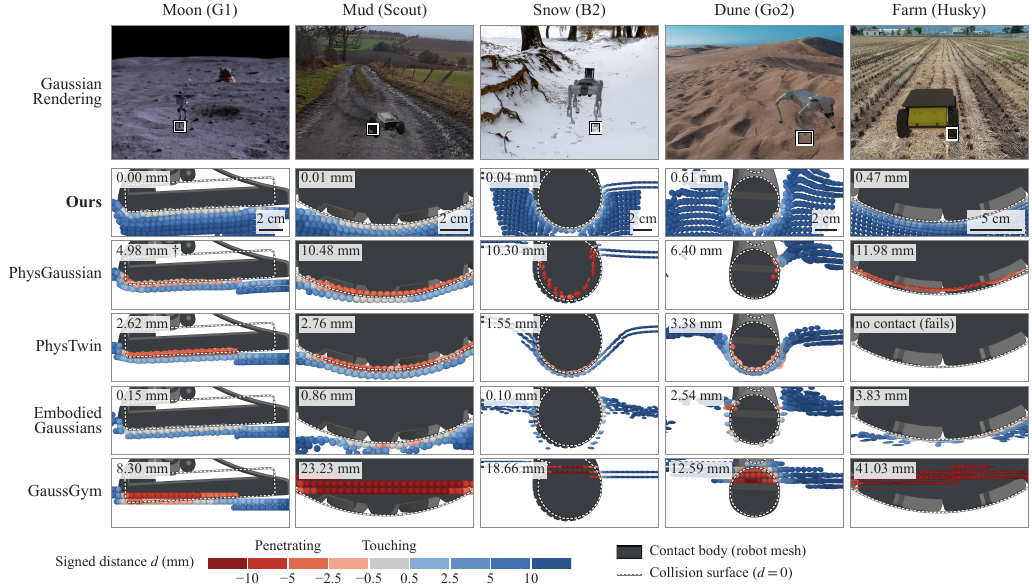}
  \caption{\textbf{Contact on the rendered Gaussians} at representative contact frames. Top: our renderings, with the region below marked. Rows below: 2\,cm cross-sections through the contact body; Gaussians are drawn as $1\sigma$ ellipsoids and colored by their signed distance $d$ to the collision surface (dashed), and the robot is drawn with its visual mesh. Numbers give the median $|d|$ of the frame. $^\dagger$PhysGaussian has no contact above 5\,N in this frame, so the number gives $|d|$ at the shown contact instead of the frame median.
}
  \label{fig:contact_G}
\end{figure*}

\begin{table}[t]
  \caption{\textbf{Real-time factor} (simulated time / wall-clock time; higher is better) on the five scenes. An {\bf RTF} of at least 1 indicates real-time interaction. Baselines run on one RTX 4090 with their recommended setting (a) and with our $10\,$mm resolution (b). For EPGS-World on four GPUs, the lowest of four repeated runs is reported. The fastest result in each scene is in bold. $^\dagger$Reimplemented on our own with no public implementation available.}

  \label{tab:realtime}
  \centering
  \footnotesize
  \setlength{\tabcolsep}{3.2pt}
  \begin{tabular}{@{}llccccc@{}}
    \toprule
    Method & Set. & Moon & Mud & Snow & Dune & Farm \\
    \midrule
    Chrono::CRM~\cite{unjhawala2025crm}          & (b) & 0.163 & 0.087 & 0.105 & 0.088 & 0.083 \\
    \multirow{2}{*}{ManiSkill2~\cite{gu2023maniskill2}}      & (a) & 0.051 & 0.019 & 0.061 & 0.021 & 0.143 \\
                                                 & (b) & 0.142 & 0.052 & 0.109 & 0.037 & 0.286 \\
    \multirow{2}{*}{PlasticineLab~\cite{huang2021plasticinelab}} & (a) & 0.700 & 0.361 & 0.329 & 0.124 & 0.817 \\
                                                 & (b) & 0.146 & 0.062 & 0.064 & 0.022 & 0.229 \\
    \multirow{2}{*}{UBSoft$^\dagger$~\cite{lin2025ubsoft}}    & (a) & 0.573 & 0.334 & 0.560 & 0.500 & 0.401 \\
                                                 & (b) & 0.243 & 0.111 & 0.190 & 0.101 & 0.155 \\
    \midrule
    EPGS-World (1 GPU)                                  & (b) & 1.083 & 0.603 & 0.316 & 0.313 & 0.514 \\
    EPGS-World (4 GPUs)                                  & (b) & \textbf{1.162} & \textbf{1.177} & \textbf{1.042} & \textbf{1.037} & \textbf{1.092} \\
    \bottomrule
  \end{tabular}
\end{table}

\subsection{Real-Time Performance}
\label{sec:exp_realtime}

We compare EPGS-World with four solvers for robot interaction with elastoplastic materials: Chrono::CRM~\cite{unjhawala2025crm}, a GPU SPH terramechanics model with active domains; the soft-body MPM of ManiSkill2~\cite{gu2023maniskill2}; PlasticineLab~\cite{huang2021plasticinelab}, a differentiable MLS-MPM simulator; and UBSoft~\cite{lin2025ubsoft}, which follows the robot with a nested multiresolution grid. All solvers run the five scenes with identical terrain particles, replayed robot motion, and material parameters mapped to their own models. Since none of them supports multiple GPUs, each baseline runs on one RTX 4090, both with its recommended setting and with our 10\,mm resolution.

As shown in Table~\ref{tab:realtime}, the baselines reach a real-time factor (RTF) of only 0.02 to 0.29 at our resolution, and at most 0.82 with their recommended, often coarser, settings. On a single GPU, EPGS-World is already faster than every baseline at the same resolution in all scenes and reaches real time in the lunar scene. With four GPUs, it achieves an RTF of 1.04 to 1.18, which makes it the only solver that runs in real time in all five scenes, on consumer GPUs.

\subsection{What You See Is What You Touch}
\label{sec:exp_contact}

We next evaluate whether robot contact acts directly on the rendered Gaussians rather than on an underlying proxy. We compare EPGS-World with four physics-based Gaussian methods: PhysGaussian~\cite{xie2024physgaussian}, which evolves Gaussians with MPM; PhysTwin~\cite{jiang2025phystwin}, which drives Gaussians with a spring-mass model; Embodied Gaussians~\cite{abouchakra2024embodied}, which attaches Gaussians to position-based dynamics particles; and GaussGym~\cite{escontrela2025gaussgym}, which renders Gaussians on rigid terrain. All methods start from the same reconstructed scene, use material parameters mapped to their own models, and follow the same replayed robot motion. In every contact frame, we measure the signed distance $d$ between the robot contact surface and the nearest rendered ellipsoid $\mathcal{E}_p$ (Eq.~\eqref{eq:shared_gaussian_geometry}) of each method, where $d=0$ means contact on the visible surface, $d>0$ a visible gap, and $d<0$ penetration into the rendered terrain.

Table~\ref{tab:contact} reports the median $|d|$. EPGS-World keeps contact on the rendered ellipsoids in all five scenes, with median deviations between $0.00$ and $0.54$\,mm, whereas the baselines deviate by up to tens of millimeters because their contact acts on particle centers, on proxy particles smaller than the rendered Gaussians, or on undeformable ground. Fig.~\ref{fig:contact_G} illustrates this at representative contact frames: the Gaussians under our feet and wheels touch the contact body, while the baselines let the robot sink into or float above the rendered terrain. In EPGS-World, the surface that the camera sees is the surface that the robot touches.

\begin{table}[t]
  \caption{\textbf{Contact on the rendered Gaussians.} Median absolute distance $|d|$ (mm; lower is better) between the robot contact surface and the nearest rendered ellipsoid over all contact frames. The best result in each scene is in bold. --: PhysTwin produces no contact in Farm because its terrain sinks before the robot arrives.}
  \label{tab:contact}
  \centering
  \footnotesize
  \setlength{\tabcolsep}{3.4pt}
  \begin{tabular}{@{}lccccc@{}}
    \toprule
    Method & Moon & Mud & Snow & Dune & Farm \\
    \midrule
    PhysGaussian~\cite{xie2024physgaussian}          & 5.06 & 9.34 & 9.78 & 10.44 & 10.71 \\
    PhysTwin~\cite{jiang2025phystwin}               & 2.61 & 2.63 & 1.68 & 2.86  & --    \\
    Embodied Gaussians~\cite{abouchakra2024embodied} & 0.24 & 0.86 & 0.22 & 2.83  & 3.78  \\
    GaussGym~\cite{escontrela2025gaussgym}           & 6.08 & 22.0 & 22.6 & 12.05 & 38.3  \\
    \midrule
    Ours                                             & \textbf{0.00} & \textbf{0.01} & \textbf{0.03} & \textbf{0.38} & \textbf{0.54} \\
    \bottomrule
  \end{tabular}
    \vspace{-0.1in}
\end{table}

\begin{figure}[t]
  \centering
  \includegraphics[width=\linewidth]{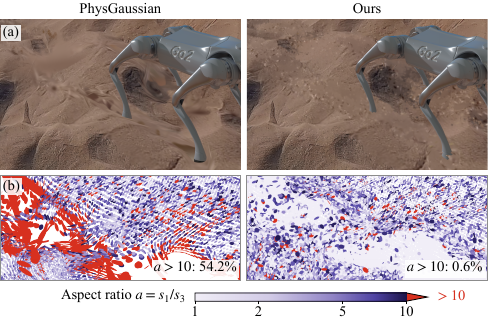}
\caption{\textbf{Gaussian shape under plastic deformation} in the Dune scene. (a)~Renderings: PhysGaussian (total deformation gradient) shows needle-like streaks, whereas Ours (EF law) keeps the Gaussians compact without streaks. (b)~Projected Gaussians colored by the aspect ratio $a$, with $a > 10$ in red; labels give the fraction with $a > 10$.}
  \label{fig:needle_dune}
  \vspace{-0.2in}
\end{figure}

\subsection{Gaussian Shape under Plastic Deformation}
\label{sec:exp_shape}

PhysGaussian~\cite{xie2024physgaussian} deforms each Gaussian kernel with the total deformation gradient, $\Sigma_p = F_p \Sigma_{0,p} F_p^{\top}$. Under large plastic shear and compression beneath the robot, $F_p$ becomes strongly anisotropic, and the kernels degenerate into needles or flat discs that corrupt the rendered surface. Following $F = F_E F_P$~\cite{stomakhin2013snow}, our EF law (Eq.~\eqref{eq:ef_shape_update}) shapes each kernel only with $F_E$ and an isotropic volume factor, so plastic flow moves the kernels without distorting them. Under the settings of Sec.~\ref{sec:exp_contact}, we report the fraction of kernels whose aspect ratio $a = s_1/s_3$, the largest over the smallest principal scale, exceeds 10 at the last frame, counting only positive definite PhysGaussian kernels. With the total deformation gradient, 20.8\% to 54.2\% of the kernels degenerate in Mud, Snow, Dune, and Farm, whereas the EF law keeps this fraction at 0.0\% to 0.6\% in Mud, Snow, and Dune and 6.4\% in Farm. On Moon, neither method produces degenerate kernels in the shallow ruts. In Dune (Fig.~\ref{fig:needle_dune}), the total deformation gradient leaves needle-like streaks around the footprint, whereas the EF law keeps the kernels compact.

\subsection{Ablation Study}
\label{sec:exp_ablation}

We ablate each acceleration in closed loop against the reference $\mathcal{R}$ of Sec.~\ref{sec:exp_accuracy} in Snow and Dune (Table~\ref{tab:ablation}).




\noindent\textbf{Multiresolution and contact anticipation.} Keeping all particles fine (All fine) preserves accuracy but lowers the RTF to 0.908 in Snow and 0.752 in Dune. Coarse particles everywhere (All coarse), or refinement only around current contacts (No anticipation), run faster but raise $e_F$ six- to sevenfold, from 0.7\% to above 5\% in Snow, near the 8\% tolerance, and from 2.4\% to 15.7\% in Dune, beyond it; the Farm volume errors (16.1\%, 14.0\%) also exceed it. Fine resolution is thus needed where the robot will touch the terrain, and only there.

\noindent\textbf{Active window.} Integrating the whole terrain every substep (No active window) is $1.7\times$ slower in Snow and $3.5\times$ in Dune over the same initial segment, and $3.6\times$ in Moon. Without the window, the GPU partition also stays fixed, so in Snow the feet cross it after 5\,s and the ownership check stops the run. Real time thus requires the window.

\noindent\textbf{Cooperative multi-GPU solver.} One or two GPUs (1 GPU, 2 GPUs) give the same accuracy but an RTF of only 0.32 and 0.73. A fixed strip partition~\cite{wang2020multigpu} (Fixed strip partition) cannot separate the overlapping contacts in Snow, Farm, and Mud; in Dune and Moon, where contacts are far apart, it is as fast as CABP or slightly faster (1.060 vs.\ 1.034 in Dune). CABP thus contributes not speed but a valid partition in every scene without a scene-specific layout.

\begin{table}[t]
  \centering
  \caption{{\bf Ablation} in closed loop against the reference $\mathcal{R}$. RTF is measured on four RTX 4090 GPUs unless noted, with all rows timed in the same ablation session, so the full model differs slightly from Table~\ref{tab:realtime}, which reports the lowest of four repeated runs. $e_F$ and $e_h$ are the relative errors (\%) of the contact force and the rut depth; errors above the 8\% tolerance are marked with $\dagger$. $^\ast$Measured on the first 4.4\,s (Snow) and 2\,s (Dune), where the full model reaches 1.130 and 1.090.}
  \vspace{-0.1in}\label{tab:ablation}
  \setlength{\tabcolsep}{3pt}
  \small
  \begin{tabular}{lcccccc}
    \toprule
    & \multicolumn{3}{c}{Snow} & \multicolumn{3}{c}{Dune} \\
    \cmidrule(lr){2-4}\cmidrule(lr){5-7}
    Configuration & RTF & $e_F$ & $e_h$ & RTF & $e_F$ & $e_h$ \\
    \midrule
    Full model             & 1.079 & 0.7 & 1.3 & 1.034 & 2.4 & 4.0 \\
    All fine               & 0.908 & 0.7 & 1.1 & 0.752 & 2.8 & 3.9 \\
    All coarse             & 1.658 & 5.3 & 5.3 & 1.130 & 15.7$^\dagger$ & 5.6 \\
    No anticipation        & 1.497 & 5.1 & 4.6 & 1.010 & 15.7$^\dagger$ & 5.6 \\
    No active window       & 0.667$^\ast$ & -- & -- & 0.309$^\ast$ & -- & -- \\
    Fixed strip partition  & \multicolumn{3}{c}{infeasible} & 1.060 & 2.8 & 4.0 \\
    1 GPU                  & 0.316 & 0.7 & 1.3 & 0.313 & 2.4 & 3.9 \\
    2 GPUs                 & 0.729 & 0.7 & 1.3 & 0.727 & 3.3 & 4.0 \\
    \bottomrule
  \end{tabular}
  \vspace{-0.1in}
\end{table}

\section{Conclusion and Limitations}
\label{sec:conclusion}



We presented EPGS-World, a framework that turns reconstructed 3D Gaussian splatting scenes into contactable elastoplastic worlds for real-time robot interaction. A single evolving covariance unifies rendering and contact, and the elastic fabric (EF) law keeps the visible terrain mechanically faithful and free of needle-like artifacts under severe plastic shear. A moving active window, contact-anticipating multiresolution particles, and the CABP multi-GPU solver with GPU-initiated exchange reach real time ($\text{RTF} > 1$) in all five scenes on consumer GPUs without NVLink. 
EPGS-World  narrows the gap between photorealistic scene representations and continuum terrain mechanics, establishing a fast, visually consistent simulation testbed for embodied AI.


\noindent \textbf{Limitations and Future Work.}
First, our multiresolution layout and contact-anticipating partitioning rely on a short-horizon planned motion to define the protected fine-resolution region; handling highly erratic or unscripted closed-loop policies may require dynamic online particle splitting rather than static pre-merging.
Second, while our physical accuracy is verified against high-resolution continuum references, validating against physical terrain measurements and evaluating closed-loop sim-to-real policy transfer remain important directions for future work.



\clearpage

\subsection*{LLM Usage Statement}

In this work, we used LLM and generative AI tools to aid and polish the writing: correcting
grammar, improving clarity and concision, and refining the English expression. And we also used LLM and generative AI tools to assist in coding. All scientific content was produced by the authors. We have not used LLM and generative AI tools for retrieval and discovery, for research ideation or execution, for drafting sections
of the paper, for generating synthetic datasets, or for proving mathematical claims.
Every AI-assisted edit was reviewed by the authors against the original text and the
underlying results before submission. We take responsibility for the final content
of this work, including text, claims, and artifacts produced with the aid of
LLM and generative AI.


{
    \small
    \bibliographystyle{ieeenat_fullname}
    \bibliography{main}
}


\appendix

\section{Additional Methodology Details}
\label{sec:supp_method}

This section supplements Section~\ref{sec:method} with technical details that the main text does not cover.

\subsection{Material Point Method with Gaussian Contact}
\label{sec:prelim_mpm}

We simulate the elastoplastic ground with the material point method (MPM), which keeps its plastic deformation and permanent imprints. Particles carry the material and its deformation history, and a background grid with spacing $\Delta x$ computes forces and contact in each substep of duration $h$. Each particle is a contactable Gaussian of Section~\ref{sec:method_contact_gs}. Besides its appearance, particle $p$ stores its mass $m_p$, reference volume $V^0_p$, position $\mathbf{x}_p$, velocity $\mathbf{v}_p$, APIC affine matrix $C_p$~\cite{jiang2015affine,jiang2017angular}, elastic deformation gradient $\mathbf{F}_{E,p}$, Kirchhoff stress $\boldsymbol{\tau}_p$, and the quantities that define its Gaussian shape, $r_{0,p}$, $A_p$, $A_{0,p}$, and $J_{v,p}$. A substep has four stages, all using quadratic B-spline weights $w_{ip}$ between particle $p$ and node $i$ at $\mathbf{x}_i$, with offset $\mathbf{d}_{ip}=\mathbf{x}_i-\mathbf{x}_p$.

\noindent\textbf{Particles to Grid (P2G).}
Particles spread their mass and momentum to nearby nodes:
\begin{equation}
m_i^n=\sum_p w_{ip} m_p,\quad m_i^n\mathbf{u}_i^n=\sum_p w_{ip} m_p\bigl(\mathbf{v}_p^n+C_p^n\mathbf{d}_{ip}\bigr).
\label{eq:p2g}
\end{equation}
The term $C_p^n\mathbf{d}_{ip}$ passes on the local rotation and shear of the particle, which a plain average would smooth out.

\noindent\textbf{Grid Update.}
Each node then accelerates under the stresses of nearby particles and gravity $\mathbf{f}_i^{\mathrm{ext}}$:
\begin{equation}
\mathbf{u}_i^{n+1}=\mathbf{u}_i^n+\frac{h}{m_i^n}\Bigl(-\frac{4}{\Delta x^2}\sum_p w_{ip} V^0_p\,\boldsymbol{\tau}_p^n\,\mathbf{d}_{ip}+\mathbf{f}_i^{\mathrm{ext}}\Bigr).
\label{eq:grid_update}
\end{equation}
As in MLS-MPM~\cite{hu2018moving}, $(4/\Delta x^2)\,w_{ip}\mathbf{d}_{ip}$ replaces the weight gradient. Boundary conditions are then applied.

\noindent\textbf{Contact on the Gaussian Ellipsoid.}
Robot contact acts on these grid velocities. For each contact, the solver finds the contact point $\mathbf{y}_p$ on the rendered ellipsoid, reads the material velocity there, and spreads the contact impulse $\mathbf{j}$ to the nodes with the contact weights $\alpha_{ip}$ of Section~\ref{sec:method_contact_gs}, $\mathbf{u}_i^{n+1}\leftarrow\mathbf{u}_i^{n+1}+\alpha_{ip}\mathbf{j}/m_i^n$. Since B-spline weights sum to one and reproduce linear functions, these weights satisfy, wherever the stencil is complete,
\begin{equation}
\sum_i\alpha_{ip}=1,\qquad \sum_i\alpha_{ip}\,\mathbf{x}_i=\mathbf{y}_p.
\label{eq:contact_weights}
\end{equation}
The grid thus receives exactly the impulse $\mathbf{j}$, and it acts at the contact point on the rendered ellipsoid rather than at the Gaussian center. For the same reason, and since $D_p=(\Delta x^2/4)\,\mathbf{I}$ for quadratic B-splines, the velocity read at the contact point is the APIC velocity of the particle there, $\mathbf{v}_p+C_p(\mathbf{y}_p-\mathbf{x}_p)$.

\noindent\textbf{Grid to Particles (G2P).}
The particles read back their velocity and affine matrix, which now include the contact impulses:
\begin{equation}
\mathbf{v}_p^{n+1}=\sum_i w_{ip}\mathbf{u}_i^{n+1},\quad C_p^{n+1}=\frac{4}{\Delta x^2}\sum_i w_{ip}\mathbf{u}_i^{n+1}\mathbf{d}_{ip}^{\top}.
\label{eq:g2p}
\end{equation}
Each particle moves by $h\mathbf{v}_p^{n+1}$, and its elastic deformation gradient is first advanced as if the whole step were elastic, $\mathbf{F}_{E,p}^{\mathrm{tr}}=(\mathbf{I}+hC_p^{n+1})\mathbf{F}_{E,p}^n$. Where the ground yields, the constitutive model below corrects this value and returns $\mathbf{F}_{E,p}^{n+1}$ and $\boldsymbol{\tau}_p^{n+1}$ for the next substep. Finally, the EF law rebuilds $A_p$ from $\mathbf{F}_{E,p}^{n+1}$ and the total volume ratio $J_p$, so the covariance $\Sigma_p$ used for rendering and for the next contact follows the deformed material. $J_p$ is not stored but recovered from the shape map, advanced with the same velocity gradient, and the stored void volume factor $J_{v,p}$.

\noindent\textbf{DP-cap Hencky elastoplasticity.}
We use the DP-cap Hencky elastoplastic constitutive model in all five scenes. Here we omit the particle index, and $p$ denotes the mean stress. With the elastic Hencky strain $\boldsymbol{\varepsilon}=\tfrac12\log(\mathbf{F}_E\mathbf{F}_E^{\top})$, its volume change $\varepsilon_v=\operatorname{tr}\boldsymbol{\varepsilon}$, and its shape change $\mathbf{e}=\operatorname{dev}\boldsymbol{\varepsilon}$, isotropic Hencky elasticity gives the Kirchhoff stress
\begin{equation}
\boldsymbol{\tau}=K\varepsilon_v\,\mathbf{I}+2\mu\,\mathbf{e}.
\label{eq:hencky}
\end{equation}
with bulk modulus $K$ and shear modulus $\mu$. Using the mean stress $p=-K\varepsilon_v$, positive in compression, and the shear stress $\mathbf{s}=2\mu\mathbf{e}$, the ground can only carry stresses in the admissible set
\begin{equation}
\mathbb{E}=\bigl\{\boldsymbol{\tau}:\ -\sigma_t\le p\le p_c,\ \ \|\mathbf{s}\|_F\le k_{\mathrm{eff}}+3\alpha p\bigr\}.
\label{eq:admissible}
\end{equation}
which has three parts: (1) a Drucker-Prager cone~\cite{klar2016drucker}, whose shear limit grows with pressure through the friction coefficient $\alpha$ and starts from the cohesion $k_{\mathrm{eff}}$; (2) a tension cutoff at $\sigma_t$; and (3) a compression cap~\cite{dimaggio1971material} at $p_c$, beyond which the ground compacts and sinks under feet and wheels. Inside $\mathbb{E}$, the response is elastic. Outside it, a return mapping~\cite{klar2016drucker} brings the trial stress back to the boundary, and the removed strain becomes permanent. Plastic compaction raises $p_c$~\cite{stomakhin2013snow}, and plastic shear lowers $k_{\mathrm{eff}}$, so the ground remembers where it has been compacted and sheared.

\subsection{Shape Bound of the EF Law}
\label{sec:supp_ef}

Section~\ref{sec:elastic_fabric} bounds the condition number of the Gaussian shape map $\mathbf{A}_p$ by the elastic distortion, $\operatorname{cond}_2(\mathbf{A}_p)\le\operatorname{cond}_2(\mathbf{F}_{E,p})\operatorname{cond}_2(\mathbf{A}_{0,p})$, and assumes that this distortion stays bounded. Here we show that the constitutive model guarantees this assumption and that Eq.~\eqref{eq:ef_shape_update} keeps the Gaussian volume consistent with the material while preserving orientation.

\noindent\textbf{Bounded elastic distortion.}
The principal stretches of $\mathbf{F}_E$ are $\exp(\varepsilon_k)$, where $\varepsilon_1\ge\varepsilon_2\ge\varepsilon_3$ are the eigenvalues of the elastic Hencky strain $\boldsymbol{\varepsilon}$. The elastic elongation is therefore $\operatorname{cond}_2(\mathbf{F}_E)=\exp(\varepsilon_1-\varepsilon_3)$, set by the gap between the largest and smallest principal strains. A volume change shifts all three strains equally and leaves this gap unchanged, so only the shape change $\mathbf{e}$ matters, and $\varepsilon_1-\varepsilon_3\le\sqrt2\,\|\mathbf{e}\|_F$. The shape change is tied to the shear stress by $\|\mathbf{s}\|_F=2\mu\|\mathbf{e}\|_F$, and the Drucker-Prager cone in Eq.~\eqref{eq:admissible} caps this stress at $k_{\mathrm{eff}}+3\alpha p\le k_{\mathrm{eff}}+3\alpha p_c$. Together,
\begin{equation}
\operatorname{cond}_2(\mathbf{F}_E)\le\exp\Bigl(\frac{k_{\mathrm{eff}}+3\alpha p_c}{\sqrt2\,\mu}\Bigr).
\label{eq:cond_fe}
\end{equation}
Physically, the ground cannot hold more shear stress than its strength allows. Any further shear becomes plastic flow, which moves the Gaussians but does not stretch them. The bound thus depends on the ratio of strength to stiffness, not on the accumulated plastic shear. The cap pressure $p_c$ grows only under compaction, and where the cap is not reached, the mean stress is limited by the load under the robot. The aspect ratio of every Gaussian therefore stays bounded throughout the simulation.

\noindent\textbf{Volume and orientation.}
With $J_{m,p}=J_{P,p}/J_{v,p}$ and $J_{P,p}=J_p/\det\mathbf{F}_{E,p}$ from Section~\ref{sec:elastic_fabric}, the determinant of Eq.~\eqref{eq:ef_shape_update} becomes
\begin{equation}
\det\mathbf{A}_p=\frac{J_p}{J_{v,p}}\det\mathbf{A}_{0,p}.
\label{eq:det_a}
\end{equation}
The Gaussian volume therefore follows the material volume. Compacted ground gets smaller Gaussians, and only dilation beyond the minimum density $\rho_{\min,p}$ is held back in $J_{v,p}$, so loosened material does not inflate its Gaussians. All factors in Eq.~\eqref{eq:det_a} are positive, so $\mathbf{A}_p$ never mirrors a Gaussian and preserves its orientation.

\subsection{Conservation under Particle Merging}
\label{sec:supp_merge}

Section~\ref{sec:windowed_multiresolution} merges a group $\mathcal{G}$ of eight children $q$ into one parent and states that the merge preserves the net internal force and its first moment, Eq.~\eqref{eq:merge_force_moments}. The proof rests on two ingredients, the stress consistency of the merged parent and two identities of the B-spline weights. We prove the first and then derive Eq.~\eqref{eq:merge_force_moments} from both. All sums over $q$ run over $q\in\mathcal{G}$.

\noindent\textbf{Stress consistency.}
The parent elastic gradient is rebuilt as $\mathbf{F}_E=\exp(\bar{\boldsymbol{\varepsilon}})$ from the volume averaged Hencky strain $\bar{\boldsymbol{\varepsilon}}=\sum_q V^0_q\boldsymbol{\varepsilon}_q/V^0$. Since $\bar{\boldsymbol{\varepsilon}}$ is symmetric, the Hencky strain of the parent is exactly $\bar{\boldsymbol{\varepsilon}}$. When the children share $\mu$ and $K$, the stress in Eq.~\eqref{eq:hencky} is linear in the strain, so
\begin{equation}
V^0\bar{\boldsymbol{\tau}}=\sum_q V^0_q\boldsymbol{\tau}_q.
\label{eq:stress_sum}
\end{equation}
The rotations of the children's elastic gradients are not passed to the parent. This does not affect Eq.~\eqref{eq:stress_sum}, because the Kirchhoff stress of an isotropic material depends only on the left stretch.

\noindent\textbf{Net force and first moment.}
On a uniform grid, quadratic B-splines satisfy partition of unity, $\sum_i w_i(\mathbf{x})=1$, and linear reproduction, $\sum_i w_i(\mathbf{x})\mathbf{x}_i=\mathbf{x}$, wherever the stencil is complete. Differentiating both identities gives
\begin{equation}
\sum_i\nabla w_i(\mathbf{x})=\mathbf{0},\qquad \sum_i\nabla w_i(\mathbf{x})\,\mathbf{x}_i^{\top}=\mathbf{I}.
\label{eq:pou}
\end{equation}
Inserting the force difference $\Delta\mathbf{f}_i$ of Eq.~\eqref{eq:merge_force_moments} into Eq.~\eqref{eq:pou} yields
\begin{equation}
\begin{aligned}
\sum_i\Delta\mathbf{f}_i&=\mathbf{0},\\
\sum_i\Delta\mathbf{f}_i\,\mathbf{x}_i^{\top}&=-\sum_q V^0_q\boldsymbol{\tau}_q+V^0\bar{\boldsymbol{\tau}}=\mathbf{0},
\end{aligned}
\label{eq:merge_force}
\end{equation}
where the last equality follows from Eq.~\eqref{eq:stress_sum}. The result also holds for the MLS force in Eq.~\eqref{eq:grid_update} used in our implementation. Linear reproduction gives $\sum_i w_{ip}\mathbf{d}_{ip}=\mathbf{0}$ and $\sum_i w_{ip}\mathbf{d}_{ip}\mathbf{x}_i^{\top}=(\Delta x^2/4)\mathbf{I}$, which become the identities of Eq.~\eqref{eq:pou} after scaling by $4/\Delta x^2$.

The net force relies only on partition of unity and holds for any stresses. The first moment also requires Eq.~\eqref{eq:stress_sum}, and hence a shared material. Both identities hold only at the merging state, since the parent and its children evolve differently afterwards. Merging is therefore restricted to the region outside the protected contact region $\mathcal{C}(t)$.

\subsection{Contact-Anticipating Bottleneck Partition}
\label{sec:supp_cabp}

Section~\ref{sec:cooperative_multi_gpu} states that CABP assigns contact clusters and their surrounding material to GPUs so that the cost is balanced and few grid nodes are shared. Here we describe the cluster construction, the cost model, and the selection and update of the cuts, as summarized in Algorithm~\ref{alg:cabp}.

\noindent\textbf{Cluster construction.}
CABP looks ahead along the planned robot trajectory. At each batch boundary $t_k$, it samples the geometry $\mathcal{B}_\ell(s)$ of every contact body $\ell$ at $M$ instants $s_1,\dots,s_M$ in the horizon $[t_k,t_k+T]$ of Eq.~\eqref{eq:protected_contact_region}. The horizontal box enclosing these samples, dilated by the reach $r_{\mathrm{inf}}$ of the contact stencils, is the anticipated footprint of body $\ell$. It marks the ground the body may affect during the horizon. Bodies whose footprints overlap may push on the same material, so they are linked into a cluster that is solved together on a single GPU. A body planned to stay above the terrain, such as a trunk, is attached to the nearest grounded body and does not link the footprints beneath it.

\begin{algorithm}[t]
\caption{CABP at a batch boundary $t_k$}
\label{alg:cabp}
\begin{algorithmic}[1]
\Require planned geometry $\mathcal{B}_\ell$, horizon $[t_k,t_k+T]$, active window $W_k$, $K$ GPUs
\Ensure cluster to GPU assignment and cuts
\For{each contact body $\ell$}
  \State form its footprint from $\mathcal{B}_\ell(s_1),\dots,\mathcal{B}_\ell(s_M)$
\EndFor
\State attach bodies above the terrain to grounded ones
\State clusters $\gets$ components of overlapping footprints
\State compute $c_j(s_m)$ for all columns with Eq.~\eqref{eq:cabp_cost}
\For{each split $(S,\{n_\sigma\})$}
  \For{each side $\sigma$}
    \State bisect on $\Lambda$ with a greedy feasibility test
  \EndFor
  \State score $\Lambda+\lambda N_{\mathrm{sh}}$
\EndFor
\State keep the split with the lowest score
\State \textbf{at each window shift:} recompute the cuts with clusters fixed to their strips, and adopt them if Eq.~\eqref{eq:cabp_recut} holds
\end{algorithmic}
\end{algorithm}

\noindent\textbf{Cost model and cut selection.}
The active window $W_k$ of Section~\ref{sec:windowed_multiresolution} is divided into $J$ columns along the direction of travel. The cost of column $j$ at instant $s_m$ predicts the wall-clock time of its particle updates and contact solves over a fixed simulated interval $\Delta t_w$:
\begin{equation}
c_j(s_m)=a\,n_j+b\sum_{\mathcal{F}\in\mathcal{S}_j} r_{\mathcal{F}}(s_m),
\label{eq:cabp_cost}
\end{equation}
where $n_j$ counts its active particles, $\mathcal{S}_j$ is the set of footprints starting in it, $r_{\mathcal{F}}(s_m)$ counts the anticipated contact rows of footprint $\mathcal{F}$, and $a$ and $b$ are calibrated unit costs. An optional lateral cut splits the window into $S\in\{1,2\}$ sides, and each side $\sigma$ is cut into $n_\sigma$ strips of consecutive columns, $K$ in total. Cuts never cross a footprint, so no cluster is split. Since all GPUs wait for the slowest one at every exchange, CABP minimizes the largest strip load over all sampled instants, which keeps the load balanced throughout the horizon:
\begin{equation}
\Lambda=\min_{\text{cuts}}\ \max_{\mathcal{P}}\ \max_{m}\ \sum_{j\in\mathcal{P}}c_j(s_m),
\label{eq:cabp_bottleneck}
\end{equation}
where $\mathcal{P}$ runs over the strips. For a fixed split, this chains-on-chains partitioning problem~\cite{pinar2004fast} is solved by bisection on $\Lambda$ with a greedy feasibility test. Because each cut adds grid nodes that are exchanged in every substep, CABP selects the split that minimizes $\Lambda+\lambda N_{\mathrm{sh}}$, where $N_{\mathrm{sh}}$ estimates these shared nodes and $\lambda$ converts them into time. The predicted real-time factor is $\Delta t_w/\Lambda$.

\noindent\textbf{Cut update.}
As the active window moves with the robot, the best cut positions drift. A host thread recomputes them for the next horizon while the GPUs run, and each cluster keeps its strip. Since moving a cut transfers particles between GPUs, the new cuts are adopted only when the time they save over the horizon exceeds the migration cost:
\begin{equation}
(\Lambda_{\mathrm{cur}}-\Lambda_{\mathrm{new}})\,\frac{T}{\Delta t_w}>c_{\mathrm{mig}}N_{\mathrm{mv}}+c_{\mathrm{set}},
\label{eq:cabp_recut}
\end{equation}
where $\Lambda_{\mathrm{cur}}$ and $\Lambda_{\mathrm{new}}$ are the bottlenecks of the current and new cuts, $N_{\mathrm{mv}}$ is the number of particles that change owner, $c_{\mathrm{mig}}$ is the migration cost per particle, and $c_{\mathrm{set}}$ is a fixed setup cost.

\section{Additional Experimental Results}
\label{sec:supp_exp}

This section supplements Section~\ref{sec:experiment} with additional experiments that further validate EPGS-World.

\subsection{Per-Substep Timing Breakdown}
\label{sec:supp_timing}

Table~\ref{tab:realtime} reports the RTF of each scene, and Table~\ref{tab:supp_timing} shows where the time of a single substep is spent. A scene runs in real time when each substep, together with its share of the wall-clock time spent outside the substeps, takes less than the simulated duration $h$ that the substep advances. 

On each GPU, the persistent kernel of Section~\ref{sec:cooperative_multi_gpu} runs separate thread blocks for the terrain, the contacts, and the robot. The terrain blocks lie on the critical path, and their time splits into four parts that add up to the substep time. The \emph{particle pass} performs G2P, the constitutive update, and P2G in one sweep over the particles. Each particle reads its velocity from the grid, updates its deformation and stress, and scatters its mass, momentum, and force back to the grid. The \emph{grid update} computes the new velocities of the nodes owned by the GPU. The \emph{exchange} covers writing the partial sums of shared nodes, reading and adding those of the other GPUs, and waiting until the global sums of Eq.~\eqref{eq:multi_gpu_grid_assembly} are complete. The \emph{wait} is the time a GPU spends idle at synchronization barriers and while it waits for the robot update of Eq.~\eqref{eq:robot_impulse_update}. The contact blocks select and solve the contact rows in parallel with the particle pass, so their time is listed separately and is not added to the substep time.

\begin{figure*}[t]
\centering
\includegraphics[width=\textwidth]{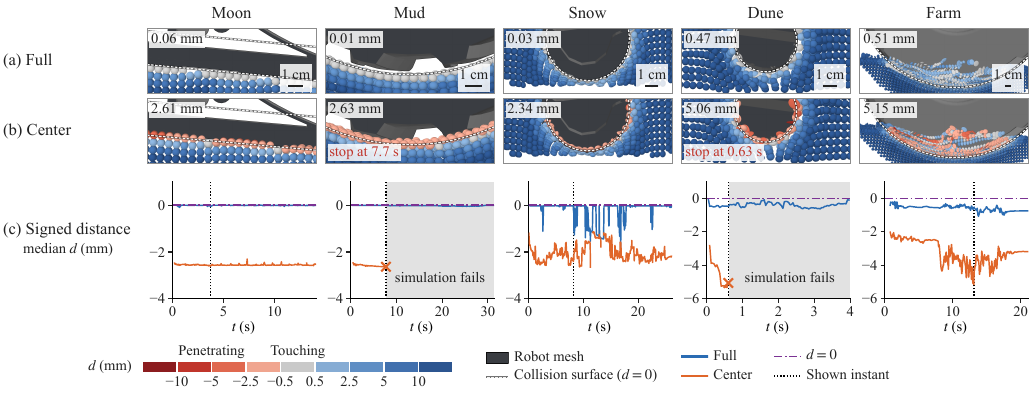}
\caption{Contact at particle centers (Center) against the full model (Full). Rows (a) and (b) show 2~cm cross-sections through the contact body at the same instant, with the Gaussians drawn as 1$\sigma$ ellipsoids colored by their signed distance $d$ to the collision surface (dashed). Numbers give the median $|d|$ of the frame. The instant is a frame of deep pressing in Center, or in Mud and Dune the last saved frame before the stop. Row (c) plots, for every frame of the run, the median $d$ over the contact records of that frame. Zero means contact on the rendered surface, and negative values mean that the robot presses into the rendered Gaussians. The dotted line marks the instant of rows (a) and (b), the cross marks where Center stops, and the gray area covers the part of the route it never reaches. Records whose nearest Gaussian center lies more than 1~mm inside the robot are excluded.}
\label{fig:abl_center}
\end{figure*}

\begin{figure*}[t]
\centering
\includegraphics[width=\textwidth]{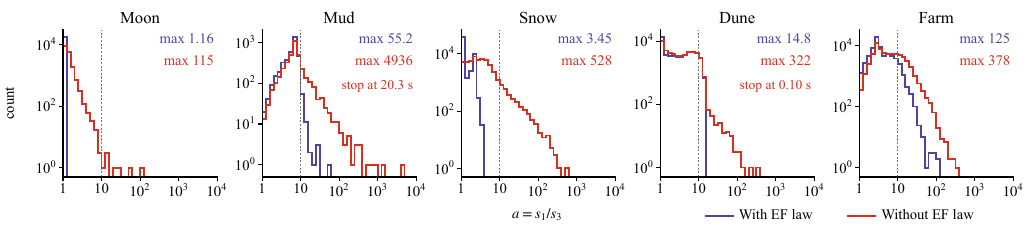}
\caption{Aspect ratio $a = s_1/s_3$ of the kernels whose shape follows the simulation, in the deformed region, with and without the EF law. Each histogram is taken at one frame of the run, namely the frame with the most elongated kernels in Moon and Snow, the last frame in Farm, and the last frame before the run without the EF law stops in Mud and Dune. The dashed line marks $a = 10$, and the labels give the largest $a$ of each run.}
\label{fig:abl_totalf}
\end{figure*}

\begin{table}[t]
\centering
\footnotesize
\setlength{\tabcolsep}{3pt}
\newcommand{\sh}[1]{\,{\scriptsize(#1)}}
\caption{Time per substep in $\mu$s on four RTX 4090 GPUs. $h$ is the simulated duration of one substep. Numbers in parentheses give the share of each terrain phase in the substep time (\%), and the four phases add up to the substep time. Other is the wall-clock time per substep spent outside the substeps, including batch launches, host work between batches, and repeated batches. The RTF equals $h$ divided by the substep time plus Other. $^*$Contact runs in parallel with the terrain phases and is not part of the substep time.}
\label{tab:supp_timing}
\begin{tabular}{@{}lrrrrr@{}}
\toprule
 & Moon & Mud & Snow & Dune & Farm \\
\midrule
$h$ & 625.0 & 1666.7 & 625.0 & 312.5 & 2500.0 \\
\midrule
Particle pass & 131.3\sh{33} & 672.6\sh{77} & 325.3\sh{61} & 147.8\sh{66} & 1842.3\sh{87} \\
Grid update   & 37.9\sh{10}  & 83.5\sh{10}  & 48.4\sh{\phantom{0}9} & 18.1\sh{\phantom{0}8} & 63.2\sh{\phantom{0}3} \\
Exchange      & 129.2\sh{32} & 52.3\sh{\phantom{0}6} & 30.0\sh{\phantom{0}6} & 15.6\sh{\phantom{0}7} & 26.4\sh{\phantom{0}1} \\
Wait          & 99.7\sh{25}  & 65.5\sh{\phantom{0}7} & 129.7\sh{24} & 41.8\sh{19} & 194.9\sh{\phantom{0}9} \\
\midrule
Substep time  & 398.1 & 873.9 & 533.4 & 223.3 & 2126.8 \\
Other         & 139.8 & 542.1 & 66.4 & 78.1 & 162.6 \\
\midrule
RTF & 1.162 & 1.177 & 1.042 & 1.037 & 1.092 \\
\midrule
Contact$^{*}$ & 48.9 & 578.0 & 257.7 & 90.1 & 1392.6 \\
\bottomrule
\end{tabular}
\vspace{-0.1in}
\end{table}

In four of the five scenes, the particle pass takes most of the substep, between 61\% and 87\%. The exchange through mapped host memory takes only 1\% to 7\%, or 16 to 52~$\mu$s. These scenes are therefore limited by the cost of updating the terrain, not by communication between GPUs. The substep time is always below $h$. The rest of the wall-clock time, listed as Other in Table~\ref{tab:supp_timing}, goes to batch launches, host work between batches, and repeated batches, and the RTF equals $h$ divided by the sum of the two.

The scenes differ in which part limits them. In Moon, the robot touches the ground on only two of the four GPUs. The other two GPUs finish their particles early and spend most of the exchange time waiting for the shared sums, so the exchange reaches 32\%. The particle pass is cheap, however, and Moon still runs well above real time. Mud has a long substep, and its substep time uses only about half of $h$, so Mud reaches the highest RTF. In Snow, the feet of the robot are owned by different GPUs. Each substep must collect their wrenches from all four GPUs before the robot moves, so the wait takes 24\%. Dune has the shortest substep, 313~$\mu$s, which leaves little room even though each substep is cheap. When sand is pushed beyond the grid region prepared for a batch, the region is enlarged and the batch runs again, and about 15\% of the substeps are computed twice. Dune therefore has the lowest RTF. In Farm, the particles next to the wheels must wait for the contact solution before they can be updated. The particle pass therefore includes the contact solve of about 1.4~ms, which makes contact the dominant cost in this scene.

\begin{table}[t]
\centering
\footnotesize
\setlength{\tabcolsep}{4pt}
\caption{Contact at particle centers (Center) in closed loop. $|d|$ is the median distance between the robot contact surface and the nearest rendered ellipsoid (mm). Full is rerun in closed loop, so its $|d|$ differs slightly from Table~\ref{tab:contact}, which is measured in replay. $e_F$, $e_h$, and $e_V$ are the relative errors against $\mathcal{R}$ (\%) as in Table~\ref{tab:accuracy}, and $^{\dagger}$ marks values above the 8\% tolerance. In Mud and Dune, Center is stopped by the contact safety checks, and $|d|$ of both rows is measured on the frames before the stop.}
\label{tab:abl_center}
\begin{tabular}{@{}llrrrrr@{}}
\toprule
 & & Moon & Mud & Snow & Dune & Farm \\
\midrule
$|d|$ & Full   & 0.00 & 0.00 & 0.03 & 0.46 & 0.57 \\
      & Center & 2.56 & 2.59 & 2.48 & 4.90 & 2.91 \\
\midrule
$e_F$ & Full   & 6.31 & 1.14 & 0.71 & 2.58 & 0.45 \\
      & Center & 10.07$^{\dagger}$ & stop & 1.73 & stop & 0.91 \\
\midrule
$e_h$ & Full   & 1.97 & 2.63 & 1.26 & 3.98 & 1.37 \\
      & Center & 2.44 & stop & 2.20 & stop & 2.21 \\
\midrule
$e_V$ & Full   & 3.91 & 7.01 & 2.00 & 1.19 & 3.08 \\
      & Center & 6.11 & stop & 4.24 & stop & 0.81 \\
\bottomrule
\end{tabular}
\vspace{-0.1in}
\end{table}

\subsection{Additional Ablation Studies}
\label{sec:supp_ablation}

Table~\ref{tab:ablation} ablates the accelerations of Section~\ref{sec:windowed_multiresolution} and the multi-GPU solver as a whole. Here we remove the remaining components of Section~\ref{sec:method} one at a time: contact on the Gaussian ellipsoids, the EF law, and GPU-initiated exchange. The first two are evaluated in closed loop against $\mathcal{R}$ in all five scenes, with the tolerances of Section~\ref{sec:exp_accuracy}, and the full model (Full) is rerun on the same machine as the variants, so its errors differ slightly from Table~\ref{tab:accuracy}. Each variant runs once. When the contact safety checks of our solver detect an invalid contact state, such as deep penetration or a contact problem with no solution, they stop the run. Such a variant fails to simulate the scene, and we mark it as stop in the tables. The exchange study concerns speed only.

\paragraph{Contact at particle centers.}
This variant applies contact at the particle centers $\mathbf{x}_p$ instead of on the ellipsoids $\mathcal{E}_p$ of Eq.~\eqref{eq:shared_gaussian_geometry}, and leaves everything else unchanged. As Table~\ref{tab:abl_center} and Figure~\ref{fig:abl_center} show, the contact surface then leaves the rendered terrain in every scene. The median $|d|$ grows from at most 0.57~mm to between 2.5 and 4.9~mm, about the reference radius $r_{0,p}$ or more, so the robot visibly sinks into the Gaussians it stands on. The cross-sections in Figure~\ref{fig:abl_center} make this directly visible: in Full, the contact body rests on the rendered ellipsoids, whereas in Center it presses into them, and the signed distance in the bottom row stays below zero along the whole route. The effect on accuracy depends on the scene. In Moon, the force error rises from 6.31\% to 10.07\% and exceeds the tolerance. In Dune, the feet sink deeper and deeper until a foot penetrates about 30~mm into the terrain, and in Mud, the contact problem of a wheel can no longer be solved. The contact safety checks therefore stop these runs at 0.63~s and 7.7~s, and the simulation fails. Snow and Farm complete, and their errors grow but stay within the tolerances. The one exception is the volume error in Farm, which drops below that of Full. Full overestimates the pressed volume by 3.1\%, and moving the contact happens to shift it the other way, while the force and rut errors in Farm both grow. Contact at particle centers thus breaks the agreement between what is rendered and what is touched, and in two of the five scenes it also makes the simulation fail.

\begin{figure}[t]
\centering
\includegraphics[width=\columnwidth]{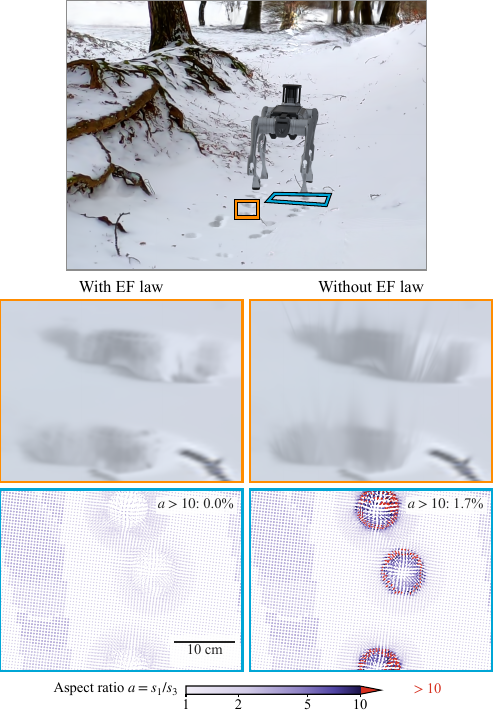}
\caption{Snow with and without the EF law. Top: rendering of the scene with the robot, with the close-up of the middle row marked in orange and the ground area of the bottom row in cyan. Middle: close-up renderings. Bottom: top view of the kernels, with $a > 10$ in red. The fractions with $a > 10$ refer to the shown area.}
\label{fig:abl_snow}
\end{figure}

\paragraph{Without the EF law.}
This variant deforms each kernel with the total deformation gradient, $\Sigma_p = F_p \Sigma_{0,p} F_p^{\top}$, while rendering and contact still share $\Sigma_p$. Table~\ref{tab:abl_totalf} counts the rendered kernels in the same way as Section~\ref{sec:exp_shape}, and Figure~\ref{fig:abl_totalf} shows the distribution of aspect ratios among the kernels whose shape follows the simulation. Under strong yielding, the kernels degenerate into needles or flat discs, which appear as streaks in the footprints of Snow (Figure~\ref{fig:abl_snow}). The fraction with $a > 10$ rises from 0.0\% to 5.1\% in Snow and from 6.5\% to 24.5\% in Farm, with the largest aspect ratio reaching 528 and 378. In Mud, the fraction rises tenfold before the run stops, and the largest aspect ratio reaches 4936. In the shallow ruts of Moon, only a few kernels under the feet exceed an aspect ratio of 100. Since contact uses the same covariance, the distorted kernels also pull the contact away from the visible surface, and in Snow the median $|d|$ grows from 0.03~mm to 1.31~mm. In Dune and Mud, the contact safety checks stop the run at 0.10~s and 20.3~s. Moon, Snow, and Farm complete within the tolerances, so there the EF law matters mainly for the rendered and contact surfaces. The degenerate fractions stay below the 20.8\% to 54.2\% of PhysGaussian~\cite{xie2024physgaussian} in Section~\ref{sec:exp_shape}, for example 5.1\% against 22.2\% in Snow, because PhysGaussian also differs in solver and material model and updates $\Sigma_p$ with first-order time steps instead of evaluating $F_p \Sigma_{0,p} F_p^{\top}$ exactly. Changing only the shape update in our solver, this variant isolates the effect of the EF law.

\begin{table}[t]
\centering
\footnotesize
\setlength{\tabcolsep}{4pt}
\caption{Kernels with and without the EF law in closed loop. Without the EF law, each kernel is deformed with the total deformation gradient, and with the EF law is the full model (Full) of Table~\ref{tab:abl_center}. $a > 10$ is the fraction of rendered kernels in the deformed region whose aspect ratio $a = s_1/s_3$ exceeds 10 at the last frame (\%), and max $a$ is the largest aspect ratio there. The run with the EF law differs slightly from Section~\ref{sec:exp_shape} because these runs are closed loop rather than replay. $^{\ddagger}$In Moon, the kernels with $a > 10$ with the EF law and most of those without it are photo kernels outside the ruts whose shape does not follow the simulation. Among the simulated kernels, the fraction is 0.0\% with and 0.04\% without the EF law, consistent with Section~\ref{sec:exp_shape}. In Mud, both runs are measured at the last frame of the run without the EF law before the stop. Most rendered kernels there are thin surface patches whose shape does not follow the simulation, which keeps both fractions small. $|d|$ and the errors are defined as in Table~\ref{tab:abl_center}, where the errors with the EF law are also listed. Where the run without the EF law stops, $|d|$ of both rows covers the frames before that stop, so the values with the EF law in Mud and Dune differ slightly from Table~\ref{tab:abl_center}. A stop marks a failed simulation, ended by the contact safety checks before the route is complete.}
\label{tab:abl_totalf}
\begin{tabular}{@{}llrrrrr@{}}
\toprule
 & & Moon & Mud & Snow & Dune & Farm \\
\midrule
$a > 10$ & With EF law    & 0.43$^{\ddagger}$ & 0.07$^{\ddagger}$ & 0.00 & 0.66 & 6.48 \\
         & Without EF law & 0.41$^{\ddagger}$ & 0.69$^{\ddagger}$ & 5.07 & stop & 24.47 \\
\midrule
max $a$ & With EF law    & 10.5$^{\ddagger}$ & 55$^{\ddagger}$   & 3.4 & 14.7 & 125 \\
        & Without EF law & 115  & 4936$^{\ddagger}$ & 528 & stop & 378 \\
\midrule
$|d|$ & With EF law    & 0.00 & 0.02 & 0.03 & 0.47 & 0.57 \\
      & Without EF law & 0.18 & 0.34 & 1.31 & 1.12 & 0.71 \\
\midrule
$e_F$ & Without EF law & 6.34 & stop & 0.90 & stop & 0.48 \\
$e_h$ & Without EF law & 1.79 & stop & 1.58 & stop & 1.51 \\
$e_V$ & Without EF law & 3.41 & stop & 2.33 & stop & 1.04 \\
\bottomrule
\end{tabular}
\end{table}

\paragraph{CPU-coordinated exchange.}
With CPU coordination, the kernels stop at every substep so that the host can collect the shared grid partials $\Phi_i^{(c)}$, add them up, and return the sums to the GPUs before the kernels are launched again. On $K = 4$ GPUs, this takes two host synchronizations and eight kernel launches per substep, whereas our GPU-initiated exchange needs one launch and one synchronization per batch of substeps. A complete CPU-coordinated solver would require restructuring the persistent kernel, so we measure a lower bound of its cost instead. A microbenchmark runs the stop, copy, synchronize, and copy back cycle with the actual number of shared nodes in each scene, assumes perfectly balanced GPUs, and counts the host summation as free. To compare the same quantity on both sides, Table~\ref{tab:abl_cpu} sets this bound against the transfer time of our exchange, that is, the exchange time of Table~\ref{tab:supp_timing} without the time spent waiting for the slowest GPU. Even at the lower bound, CPU coordination needs 75 to 124~$\mu$s per substep, 2.4 to 7.7 times the transfer time of our exchange. A real implementation would cost more, since it must also reload the kernel state after each stop and repeat the cycle in every contact iteration.

\begin{table}[t]
\centering
\footnotesize
\setlength{\tabcolsep}{4pt}
\caption{Exchange time per substep ($\mu$s) on four RTX 4090 GPUs, excluding the time spent waiting for the slowest GPU. GPU is the transfer time of our GPU-initiated exchange, measured in the full runs of Table~\ref{tab:supp_timing}. CPU is the microbenchmark lower bound of a CPU-coordinated exchange with perfectly balanced GPUs.}
\label{tab:abl_cpu}
\begin{tabular}{@{}lrrrrr@{}}
\toprule
 & Moon & Mud & Snow & Dune & Farm \\
\midrule
GPU & 19.8 & 51.8 & 28.3 & 13.7 & 25.9 \\
CPU & 75   & 124  & 117  & 106  & 75 \\
\bottomrule
\end{tabular}
\vspace{-0.1in}
\end{table}

\subsection{Sensitivity Analysis of the Protected Region and Active Window Parameters}
\label{sec:supp_sensitivity}

The protected contact region of Eq.~\eqref{eq:protected_contact_region} and the active window of Eq.~\eqref{eq:moving_window} depend on three parameters. The margin $R$ widens the region around the planned contact bodies, the horizon $T$ sets how far ahead along the planned motion the region extends, and the buffer $b$ keeps a band of terrain around the measured contact geometry inside the window. Larger values keep more terrain fine or active, which helps accuracy but costs time. We examine this trade-off in Dune, the scene with the lowest RTF in Table~\ref{tab:realtime}, by scaling one parameter at a time while keeping the others at their default values. The default values are those used for all results in the main text, and we refer to this configuration as Default. Accuracy is measured in closed loop against $\mathcal{R}$, with Default rerun alongside the variants, so its errors differ slightly from Table~\ref{tab:accuracy}. The RTF is the lowest of three runs on the machine of Table~\ref{tab:realtime}.

\begin{table}[t]
\centering
\footnotesize
\setlength{\tabcolsep}{4pt}
\caption{Sensitivity to the margin $R$, the horizon $T$, and the buffer $b$ in Dune, scaling one parameter at a time. Default is the configuration used in the main text. Fine is the number of fine particles ($10^3$). $e_F$, $e_h$, and $e_V$ are errors against $\mathcal{R}$ in closed loop (\%), and RTF is the lowest of three runs on four RTX 4090 GPUs. $^{\S}$Doubling $b$ moves the window past the end of the simulated terrain, so this row and Default below it are measured on the same segment before that point.}
\label{tab:sensitivity}
\begin{tabular}{@{}llrrrrr@{}}
\toprule
Parameter & Scale & Fine & $e_F$ & $e_h$ & $e_V$ & RTF \\
\midrule
\multicolumn{2}{@{}l}{Default} & 639 & 2.8 & 3.9 & 1.6 & 1.040 \\
\midrule
$R$ & 0.5  & 395  & 4.0 & 4.2 & 5.4 & 1.203 \\
    & 0.75 & 504  & 3.0 & 4.0 & 2.3 & 1.066 \\
    & 1.5  & 977  & 2.4 & 3.9 & 0.4 & 0.927 \\
    & 2    & 1397 & 2.7 & 4.0 & 0.9 & 0.788 \\
\midrule
$T$ & 0.5  & 442  & 7.4 & 4.5 & 6.8 & 1.089 \\
    & 2    & 639  & 2.8 & 4.0 & 2.3 & 1.046 \\
\midrule
$b$ & 0.5  & 639  & 4.6 & 4.2 & 1.7 & 1.147 \\
    & 2$^{\S}$ & 639 & 2.9 & 3.9 & 0.5 & 0.911 \\
\multicolumn{2}{@{}l}{Default$^{\S}$} & 639 & 3.0 & 4.0 & 0.9 & 1.028 \\
\bottomrule
\end{tabular}
\vspace{-0.1in}
\end{table}

In the main text, the default $R$ is 2~cm around the planned footholds and 4~cm around the planned foot paths, and the two are scaled together here. Since the particles are merged once before the run, $T$ determines how much of the planned motion is covered at that time. In Dune, whose planned route lasts about 20~s, the default $T$ already reaches the end of the route, so doubling $T$ leaves the particles unchanged, and the small differences in that row reflect run-to-run variation. The buffer $b$ is scaled along the direction of travel, where the default window keeps about 0.1~m of terrain behind the feet and 0.2~m ahead of them.

Table~\ref{tab:sensitivity} shows a clear trade-off around Default. Shrinking the protected region or the window makes the run faster but less accurate. With half the margin $R$, the number of fine particles drops by 38\% and the RTF rises to 1.203, but the volume error grows from 1.6\% to 5.4\%. Halving $T$ leaves the later part of the route coarse, and the force error rises to 7.4\%, close to the 8\% tolerance. Halving $b$ raises the force error to 4.6\%. Enlarging the region or the window, in contrast, gains little accuracy but loses real time. With 1.5 and 2 times the margin, the fine particles grow by factors of 1.5 and 2.2 and the force and rut errors barely change, while the RTF drops to 0.927 and 0.788. Doubling $b$ moves the window past the end of the simulated terrain before the route ends, so we compare it with Default on the same segment, where it lowers the RTF from 1.028 to 0.911 without a clear gain in accuracy. A margin of 0.75 times the default runs slightly faster with errors close to Default, so the default leaves some safety margin. The configuration of the main text thus lies in the range where the simulation stays both accurate and real time.

\begin{table}[t]
\centering
\footnotesize
\setlength{\tabcolsep}{3pt}
\caption{Robustness to planning errors in Dune, in replay against $\mathcal{R}$. Only the planned motion that builds $\mathcal{C}(t)$ is perturbed, while the actual motion is unchanged. Offset is the mean offset of the planned footholds divided by the 4~cm path margin. Outside is the fraction of actual contacts outside $\mathcal{C}(t)$ (\%). $e_F$ and $e_{F,\mathrm{pk}}$ are the errors of the contact force history and of the mean peak contact force against $\mathcal{R}$ as in Table~\ref{tab:accuracy} (\%). None is rerun alongside the perturbations, so its errors differ slightly from Table~\ref{tab:accuracy}. For timing errors, the two values refer to a plan ahead of and behind the robot.}
\label{tab:planning}
\begin{tabular}{@{}llrrrr@{}}
\toprule
Perturbation & Size & Offset & Outside & $e_F$ & $e_{F,\mathrm{pk}}$ \\
\midrule
None & & 0 & 0 & 4.7 & 2.6 \\
\midrule
Lateral & 1~cm & 0.25 & 0 & 4.8 & 2.2 \\
        & 2~cm & 0.50 & 0 & 5.3 & 2.0 \\
        & 4~cm & 1.00 & 21 & 8.0 & 3.5 \\
\midrule
Local heading & 2$^{\circ}$  & 0.23 & 0 & 4.7 & 3.0 \\
              & 5$^{\circ}$  & 0.57 & 0 & 4.8 & 3.6 \\
              & 10$^{\circ}$ & 1.15 & 7 & 6.7 & 1.6 \\
\midrule
Timing & 0.1~s & 0.50 & 0 / 0 & 4.9 / 5.1 & 4.0 / 2.0 \\
       & 0.2~s & 1.00 & 2 / 1 & 5.4 / 5.6 & 3.6 / 2.4 \\
       & 0.5~s & 2.50 & 4 / 0 & 6.6 / 5.9 & 5.7 / 4.3 \\
\bottomrule
\end{tabular}
\vspace{-0.1in}
\end{table}

\subsection{Robustness to Planning Errors}
\label{sec:supp_planning}

The protected contact region $\mathcal{C}(t)$ of Eq.~\eqref{eq:protected_contact_region} is built from the planned geometry $\mathcal{B}_\ell(s)$ of the contact bodies, so it can only be as good as the plan. In practice, the robot never follows its plan exactly, and the main text names this dependence as a limitation. We therefore test how accurate the simulation stays when the plan is wrong. In Dune, we keep the actual robot motion unchanged and perturb only the planned motion used to build $\mathcal{C}(t)$. The run is a replay against $\mathcal{R}$ in the sense of Section~\ref{sec:exp_accuracy}, so every perturbed run shares the same reference, and any error comes from contacts that land where the terrain was merged into coarse parents.

We apply three kinds of planning errors. A lateral offset shifts the whole plan sideways. A local heading error rotates each group of planned footholds about its own center. A timing error makes the plan lead or lag the robot, which shifts it along the route by about 2~cm per 0.1~s. We measure each perturbation by the mean offset of the planned footholds relative to the 4~cm margin around the planned foot paths, and record the fraction of actual contacts that fall outside $\mathcal{C}(t)$.

Table~\ref{tab:planning} shows that the accuracy depends on one quantity, namely how many contacts fall outside the protected region. As long as the planning error stays well within the margin, no contact leaves $\mathcal{C}(t)$, and the force error stays within 0.6 points of the 4.7\% without perturbation. Errors as large as the margin itself, such as a 4~cm lateral offset or a 10$^{\circ}$ local heading error, put 21\% and 7\% of the contacts outside $\mathcal{C}(t)$, and the force error rises to 8.0\% and 6.7\%, still at or below the 8\% tolerance. Timing errors are the easiest to absorb. Even with the plan 0.5~s ahead of or behind the robot, which is 2.5 times the margin, at most 4\% of the contacts leave $\mathcal{C}(t)$ and the force error is at most 6.6\%, because a shift along the route keeps the feet on the planned foot paths. Since we merge the particles once along the planned route, the margin should cover the expected planning error. Updating the plan from the measured robot pose during the run, as discussed in the limitations of the main text, would keep this error small.

The peak contact force is even less sensitive. Its error $e_{F,\mathrm{pk}}$, defined as in Table~\ref{tab:accuracy}, stays below 6\% for every perturbation and does not grow with the fraction of contacts outside $\mathcal{C}(t)$. For the 4~cm lateral offset, for example, it is 3.5\% while the force error reaches 8.0\%. Contacts on coarse parents thus change the shape of the force history over time, but hardly the largest load that the robot carries.

\begin{table}[t]
\centering
\footnotesize
\setlength{\tabcolsep}{10pt}
\caption{Cross-validation with Newton in replay at the same 10~mm resolution. $\rho_I$ is the ratio of the total vertical contact impulse of EPGS-World to that of Newton, and $r$ is the correlation between the two histories of the total vertical contact force. Both equal 1 for identical forces. $e_h$ and $e_V$ are the final rut depth and pressed volume errors as in Table~\ref{tab:accuracy}, with Newton as the reference (\%).}
\label{tab:newton}
\begin{tabular}{@{}lcccc@{}}
\toprule
Scene & $\rho_I$ & $r$ & $e_h$ & $e_V$ \\
\midrule
Moon & 1.072 & 0.905 & 3.5 & 3.8 \\
Mud  & 0.969 & 0.986 & 1.8 & 5.1 \\
\bottomrule
\end{tabular}
\vspace{-0.1in}
\end{table}

\subsection{Cross-Validation with the Newton Solver}
\label{sec:supp_newton}

Section~\ref{sec:exp_accuracy} compares EPGS-World with a reference $\mathcal{R}$ that runs in our own code, so an error shared by both would stay hidden. To check the simulated interaction against an independent implementation, we rerun Moon and Mud with the implicit MPM solver of Newton~\cite{newton} (version 1.8.0), an open-source GPU physics engine. Newton has its own time integration, particle-grid transfer, implicit solve, and collision handling. We add our elastoplastic constitutive model to Newton as a material model and leave the rest of its solver unchanged, so both codes simulate the same material. Both runs use the same 10~mm grid, the same material parameters and initial ground state, and the same replayed robot motion as in Section~\ref{sec:exp_accuracy}. Newton advances with a time step of 1~ms, while our explicit solver uses the substep $h$ of Table~\ref{tab:supp_timing}.

\begin{figure}[t]
\centering
\includegraphics[width=\columnwidth]{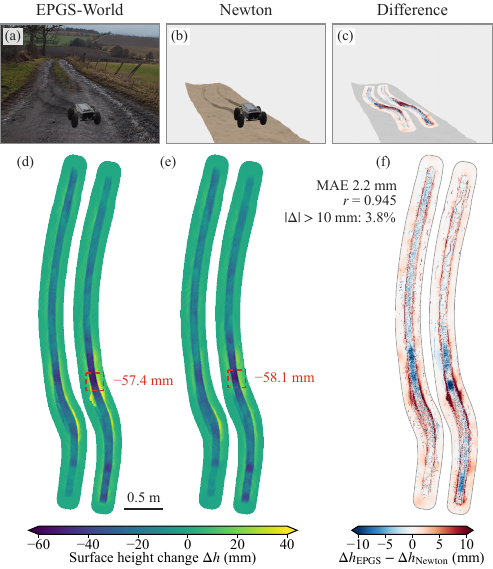}
\caption{Final ground in Mud at the end of the route. (a) EPGS-World rendered with 3DGS. (b) Newton rendered as particles. (d) and (e) Top views of the surface height change $\Delta h$, with dashed boxes at the deepest rut. (c) and (f) Difference between the two. In (f), statistics cover the ground within 0.1~m of the wheel tracks, MAE is the mean absolute difference, $r$ is the correlation between the two height maps, and the last value is the fraction of points that differ by more than 10~mm.}
\label{fig:newton}
\end{figure}

We compare the vertical contact forces on the feet and wheels over the whole route. The impulse ratio $\rho_I$ divides the total vertical impulse of our run by that of Newton and measures the overall force level. The correlation $r$ between the two force histories, sampled every 40~ms, measures whether the forces rise and fall at the same moments. Table~\ref{tab:newton} shows close agreement. The total impulse differs by 7.2\% in Moon and 3.1\% in Mud, and $r$ is 0.905 and 0.986. The final rut depth errors are 3.5\% and 1.8\%, and the pressed volume errors 3.8\% and 5.1\%. Figure~\ref{fig:newton} compares the final ruts in Mud. Within 0.1~m of the wheel tracks, the two height maps differ by only 2.2~mm on average, and the deepest rut reaches 57.4~mm in EPGS-World and 58.1~mm in Newton at the same place in the curve. The largest local differences also lie in this curve, where the ruts of EPGS-World are slightly deeper and their side ridges slightly higher. Since the two codes share only the material model, the initial state, and the robot motion, this agreement shows that the forces and imprints of EPGS-World follow from the continuum model and not from details of our implementation. An independent open-source physics engine thus reproduces the contact forces and permanent ruts of EPGS-World, which supports the physical fidelity of our simulation.

\begin{figure*}[b]
\centering
\includegraphics[width=\textwidth]{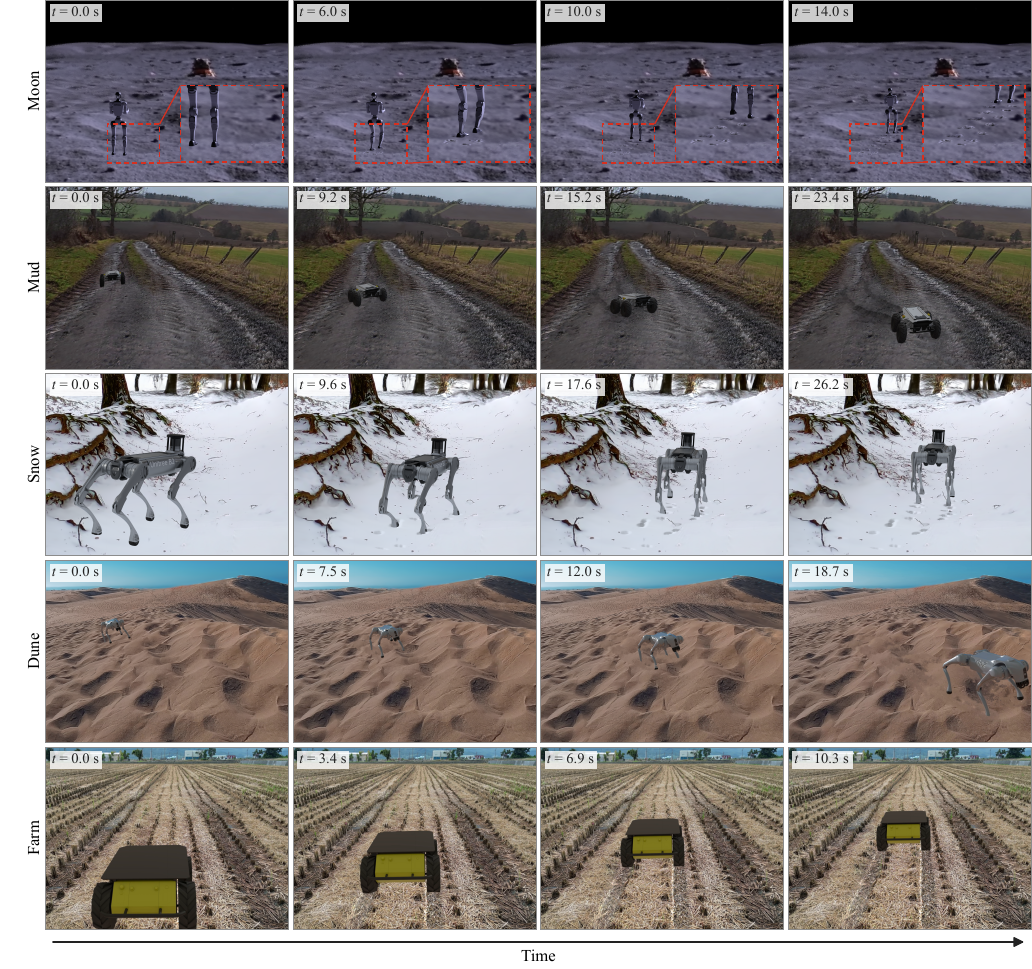}
\caption{Robot interaction with the elastoplastic environment in the five scenes, rendered with 3DGS. Each row shows four frames from the start to the end of the robot motion, and $t$ is measured from the start of the motion. In Moon, the inset magnifies the dashed region that the G1 walks over.}
\label{fig:sequence}
\end{figure*}

\section{Qualitative Results of Robot Interaction with Elastoplastic Environments}
\label{sec:supp_qual}

Figure~\ref{fig:sequence} shows the interaction of the robots with the elastoplastic environment in the five scenes of the main text: a Unitree G1 humanoid on lunar regolith, a Scout wheeled rover on soft mud, a Unitree B2 quadruped on snow, a Unitree Go2 quadruped on a sand dune, and a Husky wheeled robot on farmland soil. Each row shows four instants of the route, from the start to the end of the robot motion. As the robot advances, the footprints and ruts it leaves behind accumulate and remain in the rendered Gaussians.

\end{document}